\documentclass[11pt]{article}
\usepackage[final]{acl} 

\usepackage{times}        
\usepackage{latexsym}     
\usepackage[T1]{fontenc}  
\usepackage[utf8]{inputenc} 
\usepackage{microtype}    
\usepackage{inconsolata}  

\usepackage{amsmath}   
\usepackage{amssymb}   

\usepackage{booktabs}  
\usepackage{multirow}  
\usepackage{makecell}  
\usepackage{colortbl}  
\usepackage{arydshln}  

\usepackage{graphicx}  
\usepackage{fontawesome5} 
\usepackage{subcaption} 
\usepackage{tikz}      
\usepackage{placeins}  
\usepackage{twemojis}  

\usepackage{xcolor}    
\usepackage{textcomp}  
\usepackage{xspace}    
\usepackage{enumitem}  
\usepackage{fancyvrb}  
\usepackage{pifont}    
\usepackage{lipsum}    
\usepackage{url}       

\usepackage[cachedir=.]{minted} 
\usepackage[colorinlistoftodos]{todonotes} 

\definecolor{darkblue}{rgb}{0, 0, 0.5} 
\hypersetup{
    colorlinks=true,    
    citecolor=darkblue, 
    linkcolor=darkblue, 
    urlcolor=darkblue   
}

\definecolor{greenish}{RGB}{102,204,0}  
\definecolor{e}{RGB}{34,139,34}         
\definecolor{c}{RGB}{220,20,60}         
\definecolor{partial}{RGB}{230,159,0}   
\definecolor{nei}{RGB}{12,64,236}       
\definecolor{tableblock}{gray}{0.88}    

\definecolor{r3orange}{HTML}{C15F3C}
\definecolor{r3blue}{HTML}{2459C8}

\colorlet{r3orangehl}{r3orange!20}   
\colorlet{r3bluehl}{r3blue!18}       

\newcommand{\traced}[1]{%
  \leavevmode
  \begingroup\setbox0=\hbox{#1}%
  \rlap{\tikz[overlay, baseline=0pt]{%
    \coordinate (a) at (0.085em, -0.27em);
    \coordinate (b) at (\dimexpr\wd0-0.105em\relax, -0.27em);
    \draw[r3orange, line width=0.055em, line cap=round, dash pattern=on 0pt off 0.15em] (a) -- (b)
      coordinate[pos=0.34] (p) coordinate[pos=0.67] (q);
    \fill[black] (a) circle (0.085em);
    \fill[r3orange] (p) circle (0.085em) (q) circle (0.085em);
    \fill[r3blue] (b) circle (0.105em);}}%
  \endgroup
  #1}

\newcommand{\eat}[1]{}                   
\newcommand{\q}[1]{\textit{``#1''}}      

\newcommand{\inlineicon}[1]{\hspace{1.4pt}\raisebox{-0.2\height}{\includegraphics[height=1.2em]{#1}}\hspace{1.7pt}}

\newcommand{\circled}[1]{%
    \tikz[baseline=(char.base)]{%
        \node[
            shape=circle,
            draw,
            inner sep=0.5pt
        ] (char) {#1};
    }%
} 

\newcommand{\score}[2]{\ensuremath{\text{#1}_{\scriptscriptstyle\text{\textpm#2}}}} 

\newcommand{\method}{\textsc{R3Trace}\xspace} 

\title{%
    \traced{\textsc{\textcolor{r3orange}{R3}\textcolor{r3blue}{Trace}}}: Inspectable Long-Context Reasoning
    with Evidence Attribution
}

\author{
    \textbf{Michael Theologitis$^{1}$},
    \textbf{Brooke Fisher$^{1}$},
    \textbf{Haemin Choi$^{1}$} \\
    \textbf{Hoda Ayad$^{1}$}\textbf{,}
    \textbf{Dean Light$^{1}$}\textbf{,}
    \textbf{Benjamin Newman$^{1}$}\textbf{,}
    \textbf{Shuyue Stella Li$^{1}$}
    \\
    \textbf{Tanu Mitra$^{1}$}\textbf{,}
    \textbf{Dan Suciu$^{1}$}\textbf{,}
    \textbf{Yulia Tsvetkov$^{1}$}
    \\
    \textsuperscript{1}University of Washington \\
    Seattle, WA, USA \\
    \texttt{mthe@cs.washington.edu}
}

\begin{document}

\maketitle

\begin{abstract}


AI systems are increasingly able to navigate and reason over vast collections of text to produce grounded answers with supporting evidence. As a result, there is growing interest in using them to support knowledge work in high-stakes domains: physicians can use them to better advise patients, lawyers to build legal arguments for clients, and journalists to report on matters of public interest. Yet, understanding how these systems combine or discard information to arrive at an answer requires considerable technical expertise. In this work, we introduce \method, an AI tool that combines strong reasoning and evidence attribution capabilities over large corpora with an interactive interface that makes the intermediate steps inspectable to non-technical professionals. \method builds on recent advances in context organization with a novel multi-stage evidence attribution pipeline that decomposes attribution into smaller, per-document tasks. We evaluate \method against deep research agents, coding agents, and RAG baselines on a QA benchmark over 1.4M tokens of news articles. Across four Gemma-4 models, \method improves over the strongest baseline by an average of 20\% in answer accuracy, 12\% in evidence F1, and 28\% in evidence recall. Finally, to make our work broadly accessible, we provide \method as a standalone app for both Windows and \mbox{macOS} and release the code under the MIT License.

\end{abstract}

{\centering\fontsize{10}{12}\selectfont
  \href{https://r3trace.cs.washington.edu}{\textcolor{r3orange}{\faGlobe}~Demo}\quad
  \href{https://github.com/michaeltheologitis/r3trace#mac-apple-silicon}{\textcolor{black}{\faApple}~Mac app}\quad
  \href{https://github.com/michaeltheologitis/r3trace#windows-10-11}{\textcolor[HTML]{0078D4}{\faWindows}~Windows app}\\[0.35em]
  \href{https://drive.google.com/file/d/1WSwbZ1fhCta9Obi5XbVcflQ3VU81tSpm/view?usp=sharing}{\textcolor{black}{\faPlayCircle}~Video}\,\,\,
  \href{https://pypi.org/project/r3trace/}{\raisebox{-0.12em}{\includegraphics[height=0.95em]{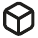}}~PyPI}\,\,\,
  \href{https://github.com/michaeltheologitis/r3trace}{\textcolor{black}{\faGithub}~Code}\,\,\,
  \href{https://github.com/michaeltheologitis/r3trace-evaluation}{\textcolor{black}{\faGithub}~Eval Code}\par}
  
\section{Introduction}

AI tools hold great promise for professionals who routinely work with large document collections, from physicians reviewing medical literature and patient records~\cite{kosuri-etal-2026-evistreams,doi:10.1056/AIdbp2500418} to lawyers examining case files~\cite{magesh2025hallucination}, and journalists making sense of public records~\cite{nguyen2026epsteinfilesengineagentic}. In these high-stake domains, providing an answer alone is simply not enough. These professionals need to see the evidence supporting an answer, understand how information from different sources was combined (or discarded), and be able to explore the  intermediate steps~\cite{10.1145/3706598.3714020, DBLP:conf/chi/WarrenSA25}. They need to remain in control of their work: to be able to audit the AI tool, exercise their own professional judgment, and stand behind their decisions~\cite{magesh2025hallucination, DBLP:conf/chi/NishalLDV26}.


Advances in AI, both in industry and academia, have given rise to remarkably capable systems for information-seeking tasks. Deep research agents~\cite{openai2025deepresearch, pmlr-v306-shao26a} and coding agents~\cite{anthropic2026claudecode, google2026antigravity, wang2025openhands} can search through vast document collections to answer complicated questions while providing supporting evidence to users. Still, these systems are notoriously difficult to inspect~\cite{pmlr-v306-arcuschin26b}: their reasoning processes are either hidden or require considerable technical expertise to understand (e.g., long and complex trajectories;  \citealp{DBLP:conf/icml/ZhangY0LHZL0W0W25}). This makes it difficult for professionals to have confidence in the answers they receive. Worse yet, many promising advances remain confined to academic papers and GitHub repositories, which are largely inaccessible to the very people who could benefit from them.

In this work, we introduce \method, an AI tool for QA over very large document collections that requires no technical expertise to use or audit. It provides an interactive workspace where users can import their documents and ask questions over them, explore intermediate artifacts, inspect their contents, and trace answers back to source passages through a visual dependency graph (\S\ref{sec:2-example-use-case} and \S\ref{sec:3-investigative-workflow-and-interface}).

\method extends the context organization method of~\citet{DBLP:journals/corr/abs-2609-27173} with a novel multi-stage evidence attribution pipeline (\S\ref{sec:4-system-design}). More specifically, each intermediate artifact (e.g., a summary) is paired  with its supporting source quotes and its dependencies on previous artifacts. This allows \method to decompose evidence attribution into smaller, per-document tasks and recursively trace the artifacts used in the final answer back to their supporting source passages. To assess its effectiveness, we evaluate \method against deep research agents, coding agents, and RAG baselines on a QA benchmark over roughly 1.4M tokens of news articles~\cite{banerjee-etal-2026-bottleneck}. Across four \texttt{Gemma-4} models~\cite{gemmateam2026gemma4technicalreport}, \method improves over the strongest baselines by an average relative gain of 20\% in answer accuracy, 12\% in evidence F1, and 28\% in evidence recall, all while remaining inspectable (\S\ref{sec:5-evals}).

Finally, to make \method accessible to non-technical professionals, we provide standalone apps for macOS and Windows. 
And, throughout the rest of the paper, we follow one such professional: a journalist using \method to investigate a real-world question over a large collection of public records from the local government of Seattle.

\vspace{-2mm}
\section{Representative Use Case}\label{sec:2-example-use-case}

\begin{figure}[t]
    \centering
  \includegraphics[width=0.97\columnwidth]{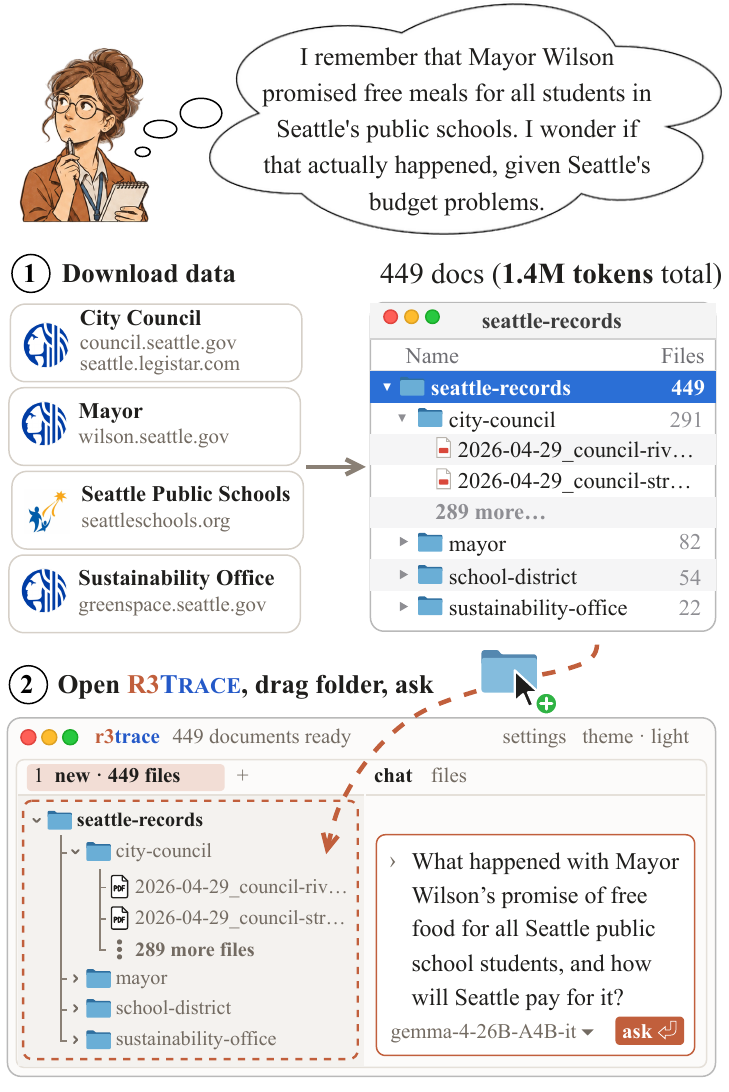}
  \caption{A motivating use case: a journalist collects public records from four government bodies in Seattle, imports them into \method, and asks a question about the Mayor's promise of free school meals in Fall 2026.}
  \label{fig:journalist-running-example}
\end{figure}

\vspace{-1mm}
In the 2025--2026 school year, 53 of Seattle's public schools did not provide free meals to all students, leaving more than 6,800 ``food-insecure'' students (i.e., those whose families do not have reliable access to food) without breakfast and lunch~\cite{jarrett2026schoolmeals}. In April 2026, just months into her first term, Mayor Katie Wilson promised \q{free school meals to every student in every school, starting this fall} ~\cite{cityofseattle2026mayorblogpost}, a glimmer of hope to many families. Nevertheless, fulfilling this promise involves navigating several layers of local government: the City Council must agree on a funding plan and may amend the Mayor's proposal, the necessary funds must be allocated to the Office of Sustainability and Environment, and the school district (a separate government with its own elected board) must enter into an agreement with the city. Most of these discussions and decisions take place in public meetings, and the records are publicly available: from  City Council amendments and voting records to weekly meeting minutes, staff memos, budget tables, and press releases.

Consider a local journalist in September 2026 who, as the new school year begins, wants to find out whether the Mayor has fulfilled her promise and, if so, how. As illustrated in Figure~\ref{fig:journalist-running-example}, she downloads all publicly available records from the government bodies for the period of April--September. This results in 449 documents with a total of 1.4M tokens (i.e., roughly 2k pages). In using AI to make sense of this large corpus, she wants to remain in control of her investigation~\cite{DBLP:conf/chi/NishalLDV26}: she needs to be able to verify its answers against the original records~\cite{DBLP:conf/fat/WolfeM24, nguyen2026epsteinfilesengineagentic} and understand \textit{how} it arrived at its conclusions and \textit{why} it used specific evidence~\cite{DBLP:conf/chi/WarrenSA25}. We show how \method supports this kind of workflow in the following sections.

\vspace{-1mm}
\section{Investigative Workflow and Interface}\label{sec:3-investigative-workflow-and-interface}

\begin{figure*}[htbp]
    \centering
  \includegraphics[width=0.99\textwidth]{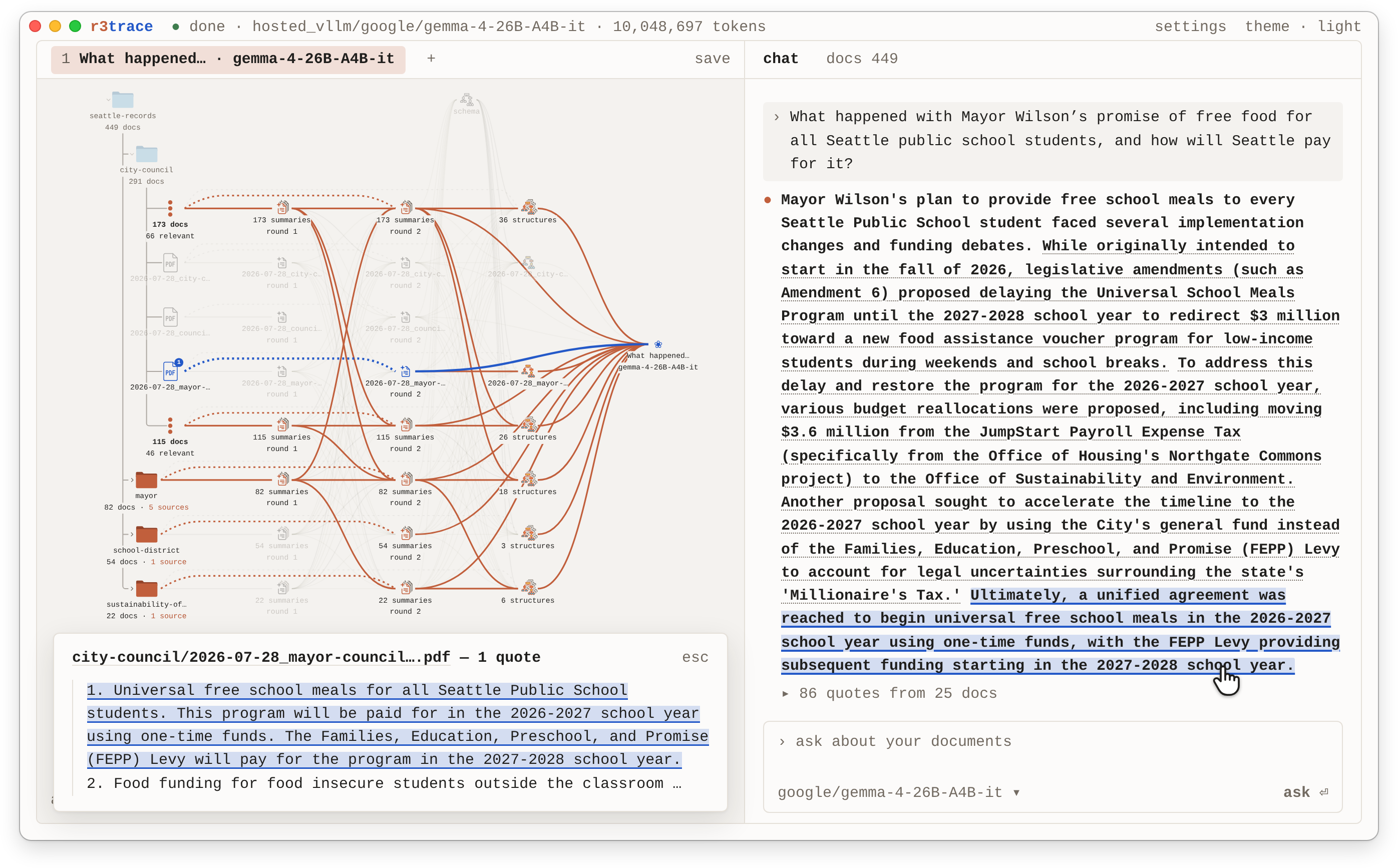}
  \vspace{-3mm}
  \caption{The \method workspace during the Seattle meals investigation. The interactive canvas (left) visualizes documents, intermediate artifacts, and their dependencies, while the chat interface (right) shows evidence-linked answers. \textcolor{r3orange}{Orange paths} trace evidence for the full answer, while \textcolor{r3blue}{blue paths} trace evidence for specific answer spans.}
  \label{fig:UI}
\end{figure*}

\vspace{-1mm}
The \method workspace consists of two tightly integrated components: an interactive canvas on the left for exploring documents, inspecting intermediate artifacts, and tracing evidence, along with a chat interface on the right for asking questions and viewing evidence-linked answers (Figure~\ref{fig:UI}).

\vspace{-1mm}
\subsection{Getting Started}

Returning to our use case (Figure~\ref{fig:journalist-running-example}), the journalist has organized the collected public records into folders and subfolders for easier navigation.


\vspace{1mm}
\noindent\textbf{Importing Files.} To begin her investigation in \method, she simply drags and drops the entire folder onto the interactive canvas on the left (see Figure~\ref{fig:journalist-running-example}). As the documents are imported, the workspace preserves their original directory hierarchy, allowing her to navigate the collection just as she had organized it on her computer.

Users can also import individual files or compressed archives. The workspace supports a sixteen file formats, ranging from plain text, PDFs, and Word to structured data and web pages (\S\ref{appendix:additional-sys-info}).

\vspace{1mm}
\noindent\textbf{Asking Questions.} The right-hand panel provides a familiar chat interface for asking questions over the document collection. For example, the journalist asks how Seattle plans to fund free school meals. Users can also explore different questions in separate tabs or ask follow-up questions. 

\subsection{Tracing and Inspecting Evidence}

Once an answer is generated, the \method canvas highlights its supporting evidence paths in \textcolor{r3orange}{orange}, connecting the answer through intermediate artifacts to verbatim quotes from the source documents (see Figure~\ref{fig:UI}). To inspect the evidence behind a specific part of the answer, users can hover over an underlined span to highlight its evidence path in \textcolor{r3blue}{blue}. The interactive canvas also allows users to explore how information flows through intermediate representations (e.g., summaries and structured artifacts) to the final answer. They can hover over individual artifacts to highlight their dependencies or click on them to inspect their contents (Figure~\ref{fig:ui-walkthrough}).

For example, in the Seattle school meals question, \method explains that the Mayor and City Council agreed to provide \q{free school meals in the 2026-2027 school year using one-time funds}, with later funding from the FEPP Levy. The journalist can click on this statement to open a preview of the source document (i.e., ``\texttt{2026-07-26\_mayor...pdf}''), with the verbatim passage highlighted in \textcolor{r3blue}{blue} (Figure~\ref{fig:UI}). This allows her to verify the answer against the source text. She can also delve deeper by clicking on the intermediate summary to see what information the LM extracted and why, as shown in Figure~\ref{fig:ui-walkthrough-summary}.

\section{System Design}\label{sec:4-system-design}

\method builds on the context organization pipeline introduced in \textsc{R3Con}~\cite{DBLP:journals/corr/abs-2609-27173}, extending it with mechanisms for scalable document processing and evidence attribution.

\subsection{Context Organization Pipeline}\label{sec:original-r3con-pipeline}

We first summarize the three-phase pipeline of \textsc{R3Con}, which forms the basis of \method.

\vspace{1.1mm}
\noindent \textbf{Iterative Summarization.} Given a question and a collection of files, \method processes the documents in parallel through multiple rounds of task-specific summarization~\cite{Dang2005OverviewOD}. In the first round, an LM generates a short summary \mbox{(\inlineicon{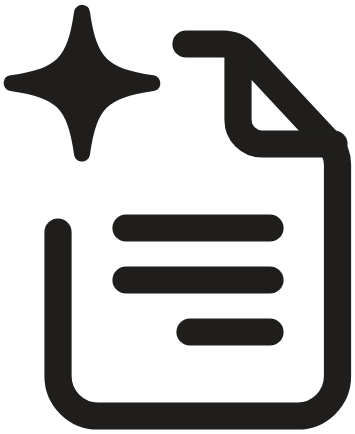})} of each document in parallel, focusing on information relevant to the question (see Figure~\ref{fig:UI}). In subsequent rounds, the LM revisits each document with the summaries from previous rounds as additional context to produce new, more informed summaries (\inlineicon{figures/icons/summary-icon.png}). This is visualized by the dense, faint-grey connections between successive rounds in Figure~\ref{fig:UI}. This iterative process allows \method to progressively reinterpret the documents and connect interdependent information across the context.

\vspace{1.1mm}
\noindent \textbf{Structuring.} Next, the LM proposes an arbitrary task-specific \texttt{Pydantic} schema \mbox{(\inlineicon{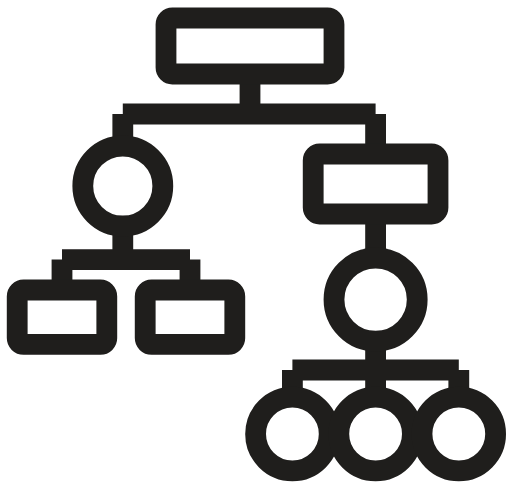})} to organize information from the original documents. Given this schema and the final-round summaries, the LM parses each document in parallel via structured outputs~\citep{DBLP:conf/emnlp/GengJP023,openai2024structuredoutputs}, producing structured artifacts of the source text \mbox{(\inlineicon{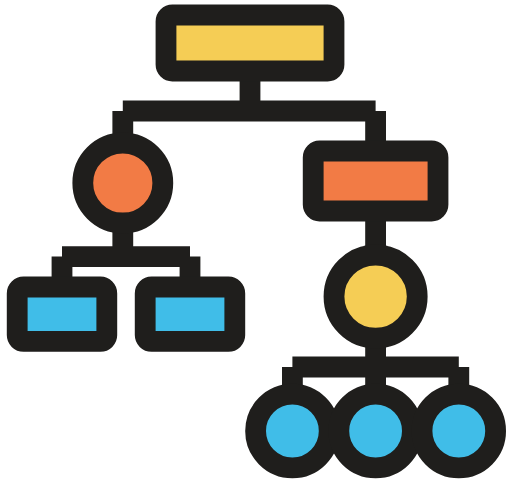})}. 

\vspace{1.1mm}
\noindent \textbf{Answer Synthesis.} Finally, the collection of summaries and structured artifacts is made available for downstream reasoning (e.g., to a coding agent).

\vspace{-0.5mm}
\subsection{Scalable Processing}

\vspace{-0.5mm}
First, \method extends the original pipeline to handle documents that exceed the LM's context window by recursively splitting them in half until each part fits within the context window, and ingesting them separately. This removes context window constraints from input documents. We also prune irrelevant documents: if a document produces an empty summary in the second round onward, we exclude it from all remaining steps.

\begin{figure}[tbp]
    \centering
  \includegraphics[width=0.99\columnwidth]{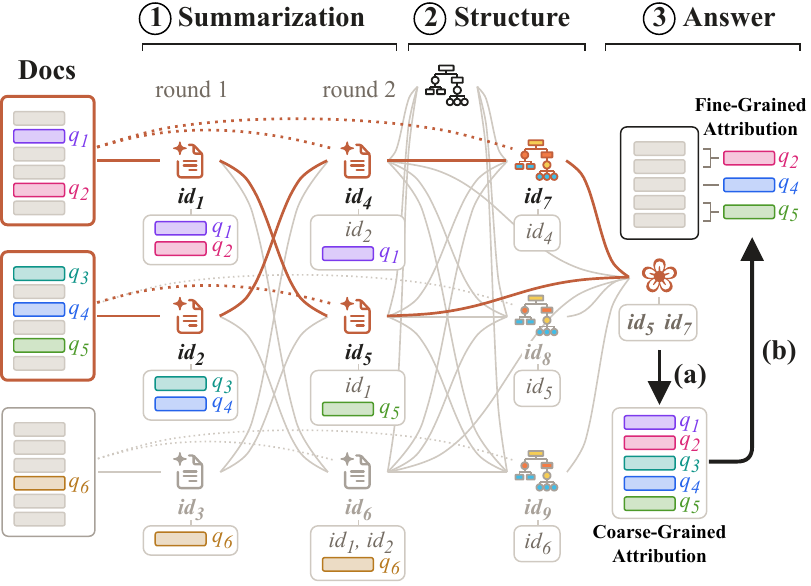}
  \caption{Overview of evidence attribution across the three stages of the \method system. As we discuss in \S\ref{sec:tracking-evidence},  intermediate artifacts record their supporting source quotes ($q_i$) and/or references to earlier artifacts they used ($id_i$). In the answering phase (\S\ref{sec:answering}), these dependencies are traced recursively to collect supporting source quotes~(a), which are then narrowed down and attributed to individual text spans in the answer (b).}
  \label{fig:evidence-attribution}
\end{figure}

\vspace{-0.5mm}
\subsection{Tracking Evidence Across Stages}\label{sec:tracking-evidence}

\vspace{-0.5mm}
To make the context organization pipeline inspectable, \method tracks supporting evidence throughout its intermediate artifacts by recording source-text quotes and dependencies between them. This allows the generated answers to be traced back to passages in the source documents (see  Figure~\ref{fig:evidence-attribution}). 

\vspace{1.1mm}
\noindent\textbf{Summaries to Source Quotes.} During the first round, each LM call summarizes a single document \mbox{(\inlineicon{figures/icons/summary-icon.png})} and is also instructed to extract verbatim quotes supporting it~\cite{DBLP:conf/acl/SlobodkinHCSD24}. This is a relatively simple task, as the LM only needs to identify supporting quotes from a \textit{single} document. For example, the first summary ($id_1$) in Figure~\ref{fig:evidence-attribution} has two supporting quotes: $q_1$ and $q_2$. 

In subsequent rounds, each document is reinterpreted using summaries from the previous round as additional context. The LM can therefore use information from other documents' summaries when reinterpreting its own document. To capture these artifact dependencies, we assign unique IDs to each summary and instruct the LM to return the IDs of the summaries it used~\cite{DBLP:conf/emnlp/GaoYYC23}. Since these IDs are known before generation, we constrain the output using a \texttt{JSON} schema \texttt{enum} containing only valid IDs. Each new summary \mbox{(\inlineicon{figures/icons/summary-icon.png})} therefore retains both its \circled{1}~direct supporting source-text quotes and \circled{2}~references to earlier summaries, whose own evidence can be traced recursively to the original documents. For example, summary $id_5$ in Figure~\ref{fig:evidence-attribution} is supported by a source quote ($q_5$) and an earlier summary ($id_1$) which can in turn be traced back to quotes $q_1$ and $q_2$.

\vspace{1.1mm}
\noindent\textbf{Matching Quotes to Source Passages.} We do not expect LMs to always be able to recite the source quotes exactly---in fact, roughly 10\% of all extracted quotes in our experiments do not exactly match any passage in the source documents (Table~\ref{tab:appendix-quote-matching-results} in \S\ref{appendix:additional-analysis}). There are several reasons for this, from strange formatting introduced during PDF conversion (e.g., many consecutive newlines and whitespaces, broken ordering of text) to difficulties with structured text. We therefore match each extracted quote against the original document using a four-step procedure. Following~\citet{DBLP:journals/corr/abs-2609-15964}, we first attempt exact matching, followed by normalized matching (e.g., ignoring differences in whitespace, capitalization, and punctuation) and matching quotes containing ellipses. If these fail, we use fuzzy string matching (\texttt{RapidFuzz} from \citealp{max_bachmann_2026_22179732}, with a similarity threshold of 0.9) to locate the passage. Each successful match is mapped back to its character offsets in the original document, allowing the workspace to highlight the corresponding source text (see Figure~\ref{fig:UI}).

\vspace{1.1mm}
\noindent\textbf{Structured Artifact Dependencies.} 
After iterative summarization, the LM uses the final-round summaries to propose a schema \mbox{(\inlineicon{figures/icons/schema-icon.png})} and populate it for each document \mbox{(\inlineicon{figures/icons/structure-icon.png})}. Since these summaries contain global information, we also instruct the LM to return the IDs of the summaries it used to create each structure, and store them alongside the artifact (Figure~\ref{fig:evidence-attribution}). Each structured artifact also receives a unique ID so it can be referenced in the answer.

\vspace{-1mm}
\subsection{Answer Evidence Attribution}\label{sec:answering}

Finally, the summaries from the last round and the structured artifacts are used to generate the answer. We instruct the LM to also return the IDs of the artifacts it used. In Figure~\ref{fig:evidence-attribution} these are the summary $id_5$ and structured artifact $id_7$.


\vspace{1.1mm}
\noindent\textbf{Coarse-Grained Attribution.} We then trace these IDs recursively through the dependency graph to collect quotes from the source documents, which is illustrated by the \textcolor{r3orange}{orange trail} in  Figure~\ref{fig:evidence-attribution}(a) and Figure~\ref{fig:UI}. This gives us a collection of quotes with high recall (Table~\ref{tab:appendix-evidence-attribution-results}), covering both direct evidence and contextual information supporting the answer.

\vspace{1.1mm}
\noindent\textbf{Fine-Grained Attribution.} To further identify which quotes support \textit{specific} parts of the answer, we follow a post-hoc approach~\cite{DBLP:conf/starsem/SanchetiGS24,DBLP:conf/emnlp/RamuGSS24}: we first use an LM to split the answer into individual information units (i.e., text spans), and then make parallel LM calls to identify the quotes that directly support each one, as illustrated in Figure~\ref{fig:evidence-attribution}(b). We can then construct and highlight the \textcolor{r3blue}{evidence trail} connecting each text span in the answer to its supporting source quotes through the dependency graph, as shown in Figure~\ref{fig:UI} with the final sentence of the answer.

\vspace{-1mm}
\section{Evaluation}\label{sec:5-evals}

\vspace{-1mm}
In this section, we aim to evaluate how well \method can attribute its answers to the \textit{right} source passages while maintaining the strong reasoning capabilities of the original system.

\vspace{-1mm}
\subsection{Setup}

\noindent \textbf{Benchmarks.} We use MultiHop-RAG~\cite{tang2024multihoprag} in the evidence-based setting of \citet{banerjee-etal-2026-bottleneck}, which requires answering multi-hop questions and citing the supporting sentences from the source documents. We use the same sample of 200 questions, each requiring reasoning over the corpus of 609 news articles (1.4M tokens).

\vspace{1mm}
\noindent\textbf{Metrics.} We first report answer accuracy. Following the guidelines of~\citet{DBLP:conf/acl/SchreiederSF26}, we evaluate evidence quality with precision, recall, and F1 against the gold evidence. For \method, we evaluate the final \textcolor{r3blue}{fine-grained} quotes (\S\ref{sec:answering}) and discuss  \textcolor{r3orange}{coarse-grained} quotes in \S\ref{appendix:additional-analysis}.

\vspace{1mm}
\noindent \textbf{Baselines.} We first evaluate the base LM with context truncation following~\citet{DBLP:conf/acl/BaiLZL0HDLZHDTL24,DBLP:conf/acl/BaiTZ0WLCX0D0L25}. We also adopt the RAG setup of~\citet{banerjee-etal-2026-bottleneck} and evaluate it with varying numbers of retrieved chunks ($K$), up to the LM's context limit. We then include two competitive deep research agents~\cite{DBLP:journals/corr/abs-2505-19253} with citation capabilities: DR-Tulu~\cite{pmlr-v306-shao26a}, and \mbox{GPT-Researcher}~\cite{Elovic_gpt-researcher} with >30K GitHub stars. Finally, we include OpenHands~\cite{wang2025openhands}, a widely adopted coding agent (>90K  stars).


\vspace{1mm}
\noindent \textbf{Models.} We use four models from the Gemma 4 family~\cite{gemmateam2026gemma4technicalreport}: \texttt{E4B}, \texttt{12B}, \texttt{26B-A4B}, and \texttt{31B}. For fair comparison, we also evaluate DR-Tulu with its RL-trained backbone, \texttt{DR-Tulu-8B}~\cite{pmlr-v306-shao26a}. We use OpenAI's \texttt{text-embedding-3-large} for RAG embeddings.

\begin{table}[t]
    \centering
    \setlength{\tabcolsep}{3pt}
    \resizebox{0.985\columnwidth}{!}{%
    \begin{tabular}{lcccc}
            \toprule
        \multirow{2}{*}{\textbf{Method}} &
        \multirow{2}{*}{\makecell{\textbf{Answer}\\\textbf{Accuracy}}} &
        \multicolumn{3}{c}{\textbf{Evidence (Quotes)}} \\
        \cmidrule(l){3-5}
        & & \textbf{Precision} & \textbf{Recall} & \textbf{F1} \\
        \csname @@input\endcsname templated/main_results_table.tex
        \bottomrule
    \end{tabular}}
    \vspace{-1mm}
    \caption{Results on MultiHop-RAG: accuracy and citation precision, recall, and F1 (\%, with SEs in subscript). \textsuperscript{\textdagger}We truncate to fit the context window. For RAG, we report the best-performing value of $K$ (see Figure~\ref{fig:rag-at-k}).}
    \label{tab:evaluation-results}
\end{table}

\vspace{-1mm}
\subsection{Results}

\noindent\textbf{\method gives more accurate answers.} As shown in Table~\ref{tab:evaluation-results}, \method consistently achieves the highest answer accuracy across all four Gemma models, with improvements of up to \textcolor{green!50!black}{+17.5 pp} over the strongest baselines.

\vspace{1.1mm}
\noindent\textbf{\method improves citation quality.} \method achieves the highest F1 score across all four Gemma models, with improvements of up to \mbox{\textcolor{green!50!black}{+9.8 pp}} over the strongest baselines. In particular, \method achieves substantially higher recall on the three larger models, with improvements of up to \textcolor{green!50!black}{+22.1 pp}. Finding the right evidence in long contexts can be difficult even when the answer is correct: for example, DR-Tulu achieves competitive answer accuracy but struggles with citations. \method achieves strong performance on both.

\vspace{-1mm}
\section{Qualitative Analysis}\label{sec:6-qualitative-analysis}

\vspace{-1mm}
Returning to our use case, the journalist wants to know whether Mayor Wilson kept her promise of free school meals and how the program will be funded. As shown in Figure~\ref{fig:UI}, \method with \texttt{Gemma-4-26B-A4B} correctly identifies that an agreement was reached to \q{begin universal free school meals in the 2026-2027 school year} using \q{one-time funds}. This is also confirmed by a recent news article~\cite{emeraldcitywire2026schoolmeals}. 


To better understand the difficulty of this task, we also evaluate Claude Code with \texttt{Opus-5.5} and \texttt{Sonnet-5.5} at varying reasoning effort levels, and run each configuration ten times. As shown in Figure~\ref{fig:running-example-results}, we find that \method with \texttt{Gemma-4-31B} answers both parts of the question correctly in all runs at a cost of just \$0.47 per run. Claude Code achieves the same score only with \texttt{Sonnet} at high effort (\$1.56) or \texttt{Opus} at medium or high effort (\$2.74 and \$4.02, respectively). We describe the full experimental setup and results in \S\ref{app:6-qualitative-analysis}.

\vspace{-1mm}
\section{Related Work}

\vspace{-1mm}
Deep research agents have become the go-to approach for answering complex questions with citations~\cite{DBLP:conf/acl/XiLXZSGZLYZ26}. Examples include NVIDIA's AI-Q~\cite{nvidia2026aiq}, OpenResearcher~\cite{DBLP:conf/emnlp/LiJMZNZZXZC26}, and many others~\cite{openai2025deepresearch, pmlr-v306-shao26a, Elovic_gpt-researcher, li2026webweaver, haas2026deepresearch}. Nevertheless, providing accurate, fine-grained citations remains challenging, both in general-purpose QA~\cite{DBLP:conf/acl/ZhangBLGLZC0DFL25, DBLP:conf/icml/ChuangC0W0LG0Y25, wan2025generationprograms} and in specialized domains such as scientific literature~\cite{DBLP:conf/acl/SinghCHNHKWDF25, Asai2026Synthesizing, joshi2026sliders}. \method not only improves the quality of citations, but also allows users to trace how the supporting evidence was used to arrive at an answer.

Other systems have explored ways to make LM outputs more inspectable~\cite{DBLP:conf/acl/0010BEMCCTBM0TS25, DBLP:conf/acl/LevyHMRKS26, zhang-etal-2026-reasoninglens}. Notably, ReasonGraph~\cite{DBLP:conf/acl/LiSC25a} visualizes generated reasoning steps as graphs, while PaperTrail~\cite{DBLP:conf/chi/Martin-BoyleLBK26} allows users to inspect the evidence behind individual claims. \method brings these ideas together in an interactive workspace.

\section{Conclusions}

\vspace{-1mm}
In this work, we introduce \method, an AI tool for inspectable long-context reasoning that visually traces its answers back to supporting evidence. \method outperforms competitive deep research agents in both citation quality and answer accuracy, all while remaining inspectable. We release \method as a standalone app for both macOS and Windows to enable real-world professionals reason over large corpora, audit the answers they receive, and ultimately remain in control of their work.




\section*{AI Use Statement}

We used Claude Code to assist with writing code for \method. All code was manually reviewed by us, and each pull request was carefully audited before merging. We also used ChatGPT for minor grammatical edits to the manuscript. We take full responsibility for the final content of this work.




\section*{Ethical Considerations}

We host a public live demo of \method that is free to use (with API costs covered by us), requires no account, and uses no cookies. In this section, we describe our research data collection practices and the measures we take to protect user privacy.

\vspace{2mm}
\noindent\textbf{Voluntary Research Logging and Privacy.} To study real-world long-context reasoning and improve \method, the demo offers optional research logging approved by the University of Washington's Institutional Review Board (IRB; STUDY00027246). Before starting a session, visitors are shown a research use notice and choose whether to opt in (confirming they are 18 or older) or opt out. Visitors who opt out receive full access to the demo without any research data being retained: their uploaded documents, questions, and answers exist only in an isolated session and are deleted when the browser tab is closed or reloaded, or after 30 minutes of inactivity. Opted-in visitors may also opt out at any point during their session to discard any data captured in that tab.

For visitors who opt in, we retain extracted document text and filenames, submitted questions, intermediate reasoning traces and answers, and session and execution metadata (i.e., ephemeral per-tab session IDs, consent records, model and software configurations, timestamps, latencies, token counts, estimated API costs, and error logs), but not the original binary files. We do not request names or email addresses, nor do we record IP addresses. When an opted-in session ends, its logs are encrypted using public-key cryptography, with the private key kept strictly offline by the research team---so even the demo server cannot decrypt stored logs---and the temporary session folder is immediately deleted. Collected data are used solely for academic research, and only thoroughly de-identified, non-private, and legally redistributable excerpts may be included in future research publications.

\vspace{2mm}
\noindent\textbf{Third-Party Processing and Sensitive Documents.} Regardless of consent choice, document content and questions submitted to the hosted demo are sent to OpenAI's API to generate answers. Although we keep OpenAI data sharing disabled so inputs are not used for model training, requests remain subject to OpenAI's API data retention policy. We therefore advise users against uploading sensitive, confidential, or personally identifiable documents to the hosted demo. Users working with such material can instead download the \method app for macOS or Windows and use an LM of their choice, either running it locally to keep all data on-device or accessing it through an API with a data retention policy that meets their needs.



\FloatBarrier

\bibliography{references}

\begin{thebibliography}{52}
\providecommand{\natexlab}[1]{#1}

\bibitem[{{Anthropic}(2026)}]{anthropic2026claudecode}
{Anthropic}. 2026.
\newblock \href {https://claude.com/product/claude-code} {{Claude Code}}.
\newblock Computer software. Accessed: November 26, 2026.

\bibitem[{Arcuschin et~al.(2026)Arcuschin, Janiak, Krzyzanowski, Rajamanoharan, Nanda, and Conmy}]{pmlr-v306-arcuschin26b}
Iv\'{a}n Arcuschin, Jett Janiak, Robert Krzyzanowski, Senthooran Rajamanoharan, Neel Nanda, and Arthur Conmy. 2026.
\newblock \href {https://proceedings.mlr.press/v306/arcuschin26b.html} {Chain-of-thought reasoning in the wild is not always faithful}.
\newblock In \emph{Proceedings of the 43rd International Conference on Machine Learning}, volume 306 of \emph{Proceedings of Machine Learning Research}, pages 3354--3405. PMLR.

\bibitem[{Asai et~al.(2026)Asai, He, Shao, Shi, Singh, Chang, Lo, Soldaini, Feldman, D’Arcy, Wadden, Latzke, Sparks, Hwang, Kishore, Tian, Ji, Liu, Tong, Wu, Xiong, Zettlemoyer, Neubig, Weld, Downey, Yih, Koh, and Hajishirzi}]{Asai2026Synthesizing}
Akari Asai, Jacqueline He, Rulin Shao, Weijia Shi, Amanpreet Singh, Joseph~Chee Chang, Kyle Lo, Luca Soldaini, Sergey Feldman, Mike D’Arcy, David Wadden, Matt Latzke, Jenna Sparks, Jena~D. Hwang, Varsha Kishore, Minyang Tian, Pan Ji, Shengyan Liu, Hao Tong, and 9 others. 2026.
\newblock \href {https://doi.org/10.1038/s41586-025-10072-4} {Synthesizing scientific literature with retrieval-augmented language models}.
\newblock \emph{Nature}, 650(8103):857--863.

\bibitem[{Bachmann et~al.(2026)Bachmann, layday, thomasryde, dotlambda, Verachten, Kokkinou, Schreiner, Fihl-Pearson, dheeraj, Vioshim, pekkarr, Górny, Sherman, Le, Clauss, Suryanshi, odidev, irapandey, glynn, beerpsi, Zash, Gao, H, tr~halfspace, Renkamp, Jun, Tang, Moine, and Rosin}]{max_bachmann_2026_22179732}
Max Bachmann, layday, thomasryde, dotlambda, Bruno Verachten, Georgia Kokkinou, Henry Schreiner, Jeppe Fihl-Pearson, dheeraj, Vioshim, pekkarr, Michał Górny, Moshe Sherman, Cristian Le, Christian Clauss, Suryanshi, odidev, irapandey, glynn, and 10 others. 2026.
\newblock \href {https://doi.org/10.5281/zenodo.22179732} {rapidfuzz/rapidfuzz: Release 3.14.6}.

\bibitem[{Bai et~al.(2024)Bai, Lv, Zhang, Lyu, Tang, Huang, Du, Liu, Zeng, Hou, Dong, Tang, and Li}]{DBLP:conf/acl/BaiLZL0HDLZHDTL24}
Yushi Bai, Xin Lv, Jiajie Zhang, Hongchang Lyu, Jiankai Tang, Zhidian Huang, Zhengxiao Du, Xiao Liu, Aohan Zeng, Lei Hou, Yuxiao Dong, Jie Tang, and Juanzi Li. 2024.
\newblock \href {https://doi.org/10.18653/V1/2024.ACL-LONG.172} {Longbench: {A} bilingual, multitask benchmark for long context understanding}.
\newblock In \emph{Proceedings of the 62nd Annual Meeting of the Association for Computational Linguistics (Volume 1: Long Papers), {ACL} 2024, Bangkok, Thailand, August 11-16, 2024}, pages 3119--3137. Association for Computational Linguistics.

\bibitem[{Bai et~al.(2025)Bai, Tu, Zhang, Peng, Wang, Lv, Cao, Xu, Hou, Dong, Tang, and Li}]{DBLP:conf/acl/BaiTZ0WLCX0D0L25}
Yushi Bai, Shangqing Tu, Jiajie Zhang, Hao Peng, Xiaozhi Wang, Xin Lv, Shulin Cao, Jiazheng Xu, Lei Hou, Yuxiao Dong, Jie Tang, and Juanzi Li. 2025.
\newblock \href {https://doi.org/10.18653/V1/2025.ACL-LONG.183} {Longbench v2: Towards deeper understanding and reasoning on realistic long-context multitasks}.
\newblock In \emph{Proceedings of the 63rd Annual Meeting of the Association for Computational Linguistics (Volume 1: Long Papers), {ACL} 2025, Vienna, Austria, July 27 - August 1, 2025}, pages 3639--3664. Association for Computational Linguistics.

\bibitem[{Banerjee et~al.(2026)Banerjee, Aijaz, Tabassum, Xie, Nakov, and Stoyanov}]{banerjee-etal-2026-bottleneck}
Debopriyo Banerjee, Owais Aijaz, Ahmer Tabassum, Zhuohan Xie, Preslav Nakov, and Veselin Stoyanov. 2026.
\newblock \href {https://doi.org/10.18653/2026.findings-emnlp.2222} {The bottleneck is retrieval, not reading: Diagnosing evidence-based generation with {RAG} for long context question answering}.
\newblock In \emph{Findings of the {A}ssociation for {C}omputational {L}inguistics: {EMNLP} 2026}, pages 47578--47613, Budapest, Hungary. Association for Computational Linguistics.

\bibitem[{Chuang et~al.(2025)Chuang, Cohen{-}Wang, Shen, Wu, Xu, Lin, Glass, Li, and Yih}]{DBLP:conf/icml/ChuangC0W0LG0Y25}
Yung{-}Sung Chuang, Benjamin Cohen{-}Wang, Zejiang Shen, Zhaofeng Wu, Hu~Xu, Xi~Victoria Lin, James~R. Glass, Shang{-}Wen Li, and Wen{-}tau Yih. 2025.
\newblock \href {https://proceedings.mlr.press/v267/chuang25a.html} {Selfcite: Self-supervised alignment for context attribution in large language models}.
\newblock In \emph{Forty-second International Conference on Machine Learning, {ICML} 2025, Vancouver, BC, Canada, July 13-19, 2025}, volume 267 of \emph{Proceedings of Machine Learning Research}. {PMLR} / OpenReview.net.

\bibitem[{Chung et~al.(2026)Chung, Swaminathan, Goodell, Kim, Reincke, Han, Deverett, Sadeghi, Ariss, Ghanem, Seong, Lee, Coombes, Bradshaw, Sufian, Hong, Nguyen, Rasouli, Kamra, Burbridge, McAvoy, Saffary, Ma, Dash, Xie, Wang, Schmiesing, Shah, and Aghaeepour}]{doi:10.1056/AIdbp2500418}
Philip Chung, Akshay Swaminathan, Alex~J. Goodell, Yeasul Kim, S.~Momsen Reincke, Lichy Han, Ben Deverett, Mohammad~Amin Sadeghi, Abdel-Badih Ariss, Marc Ghanem, David Seong, Andrew~A. Lee, Caitlin~E. Coombes, Brad Bradshaw, Mahir~A. Sufian, Hyo~Jung Hong, Teresa~P. Nguyen, Mohammad~R. Rasouli, Komal Kamra, and 10 others. 2026.
\newblock \href {https://doi.org/10.1056/AIdbp2500418} {Verifying facts in patient care documents generated by large language models using electronic health records}.
\newblock \emph{NEJM AI}, 3(1):AIdbp2500418.

\bibitem[{Coelho et~al.(2025)Coelho, Ning, He, Mao, Paladugu, Setlur, Jin, Callan, Magalh{\~{a}}es, Martins, and Xiong}]{DBLP:journals/corr/abs-2505-19253}
Jo{\~{a}}o Coelho, Jingjie Ning, Jingyuan He, Kangrui Mao, Abhijay Paladugu, Pranav Setlur, Jiahe Jin, Jamie Callan, Jo{\~{a}}o Magalh{\~{a}}es, Bruno Martins, and Chenyan Xiong. 2025.
\newblock \href {https://doi.org/10.48550/ARXIV.2505.19253} {Deepresearchgym: {A} free, transparent, and reproducible evaluation sandbox for deep research}.
\newblock \emph{CoRR}, abs/2505.19253.

\bibitem[{Dang(2005)}]{Dang2005OverviewOD}
Hoa~Trang Dang. 2005.
\newblock \href {https://duc.nist.gov/pubs/2005papers/OVERVIEW05.pdf} {Overview of {DUC} 2005}.
\newblock In \emph{Proceedings of the Document Understanding Conference}, pages 1--12, Vancouver, Canada.

\bibitem[{Elovic(2026)}]{Elovic_gpt-researcher}
Assaf Elovic. 2026.
\newblock \href {https://github.com/assafelovic/gpt-researcher} {{GPT-Researcher}}.
\newblock PyPI version 0.17.0 (GitHub release v3.8.0, commit 273a073).

\bibitem[{{Emerald City Wire staff}(2026)}]{emeraldcitywire2026schoolmeals}
{Emerald City Wire staff}. 2026.
\newblock \href {https://emeraldcitywire.com/articles/seattle-schools-now-serve-free-meals-to-every-student-mwc2zfk7} {{Seattle} schools now serve free meals to every student}.
\newblock Accessed: November 26, 2026.

\bibitem[{Gao et~al.(2023)Gao, Yen, Yu, and Chen}]{DBLP:conf/emnlp/GaoYYC23}
Tianyu Gao, Howard Yen, Jiatong Yu, and Danqi Chen. 2023.
\newblock \href {https://doi.org/10.18653/V1/2023.EMNLP-MAIN.398} {Enabling large language models to generate text with citations}.
\newblock In \emph{Proceedings of the 2023 Conference on Empirical Methods in Natural Language Processing, {EMNLP} 2023, Singapore, December 6-10, 2023}, pages 6465--6488. Association for Computational Linguistics.

\bibitem[{{Gemma Team} et~al.(2026){Gemma Team}, Abd, Aggarwal, Algayres, Andreev, Bachem, Ballantyne, Brick, Cărbune, Casbon, Chaturvedi, Chawla, Cotruta, Coucke, Culliton, Dadashi, Dixon, Elhawaty, Evci, Farabet, Ferret, Galgani, Girgin, Grill, Grootendorst, Guo, Hardin, He, Hernandez, Homburger, Hussenot, Ji, Joulin, Kamath, Kassraie, Lacombe, Lahoti, Liu, Martins, Martins, Matejovicova, Merhej, Momchev, Mondal, Mullins, Panyam, Pathak, Perrin, Pinto, Pot, Pouget, Ramé, Ramos, Reid, Rim, Rivière, Roth, Rouillard, Sanseviero, Sessa, Settle, Sinopalnikov, Smoot, Stanczyk, Steiner, Stewart, Tolstikhin, Tschannen, Tsitsulin, Vieillard, Wu, Xu, Yang, Yvinec, Zhang, Zhang, Zou, Aagnes, Abdelhamed, Adamek, Agrawal, Agrawal, Alabdulmohsin, Alayrac, Alon, Amarnath, Anand, Anastasiou, Ariafar, Aubet, Axiotis, Barbero, Barral, Bendebury, Bergmann, Bileschi, Black, Blondel, Borgeaud, Bražinskas, Burnell, Busa-Fekete, Cai, Calandriello, Cameron, Caucheteux, Chaabouni, Chadha, Chan, Chen, Chen, Chen, Chen, Cheng,
  hsiang Chien, Chinaev, Chou, Chu, Coleman, Consul, Conway-Rahman, Crowell, Cutler, Dani, Daruki, Das, Deutsch, Dikkala, Ding, Ding, Dodhia, Donhauser, Doshi, Dragan, Druinsky, Dua, Egyed, Eisenbud, Eppens, Fan, Fatemi, Fathullah, Feinberg, Ferev, Flennerhag, Fujimoto, Oliveira, Galatzer-Levy, Gante, Geisler, Ghosal, Girgis, von Glehn, Go, Gokhale, Grills, Gu, Gupta, Gupta, Guruganesh, Hadsell, Harkous, Harlalka, Hassabis, Hauth, Heyward, Hosseini, Hsia, Hsu, Huang, Huang, Hui, Hutter, I, Iliopoulos, Jain, Jawahar, Ji, Jin, Johnson, Joshi, Kandoor, Kang, Kavukcuoglu, Kazemi, Kenealy, Khalifa, Kirk, Korotkov, Kothawade, Kovalev, Kovelamudi, Kraft, Kumar, Kumar, Kuppam, Lannin, Lee, Lee, Lepikhin, Levkovitch, Li, Li, Liévin, Lin, Lin, Liu, Liu, Liu, Liu, Lobov, Lunayach, Ma, Madan, Maksai, Malmi, Matuszak, McDuff, Menghani, Mikuła, Mirylenka, Misiunas, Misra, Mitran, Mohamed, Mukha, Noland, O'Donnell, O'Donoghue, Olszewska, Orlando, Pan, Panigrahy, Parekh, Perez-Nieves, Park, Paskie, Peng, Petrini, Petrov,
  Pfeiffer, Piot, Plomecka, Poder, Ponce, Pramanik, Racz, Rajan, Ramanovich, Rao, Ritter, Rodrigues, Rosen, Rybiński, Sachdeva, Sander, Sathyanarayana, Savla, Schmidgall, Schuster, Scrivener, Seguin, Sellergren, Severyn, Shafran, Shah, Shahriari, Shangguan, Shenoy, Shenoy, Shivanna, Sho, Spangher, Stokowiec, Strother, Su, Sun, Sundararajan, Tacchetti, Taege, Tafti, Tarbouriech, Tekur, Thakoor, Thapa, Traverse, Treven, Tu, Tung, Çağlar Ünlü, Veličković, Venkat, Venkatesh, Venkiteswaran, Visin, Vitvitskyi, Vodrahalli, Wang, Wang, Warkentin, Wassenberg, Wieting, Wu, Xiao, Xu, Xu, Xue, Yadav, Yan, Yang, Yang, Yang, Ying, Yoo, Zadimoghaddam, Zafar, Zhang, Zhang, Zhang, Zhang, Zhao, Zhou, and Zou}]{gemmateam2026gemma4technicalreport}
{Gemma Team}, Sherif~El Abd, Vaibhav Aggarwal, Robin Algayres, Alek Andreev, Olivier Bachem, Ian Ballantyne, Cormac Brick, Victor Cărbune, Michelle Casbon, Mayank Chaturvedi, Aditya Chawla, Victor Cotruta, Alice Coucke, Phil Culliton, Robert Dadashi, Lucas Dixon, Mohamed Elhawaty, Utku Evci, and 304 others. 2026.
\newblock \href {https://arxiv.org/abs/2607.02770} {Gemma 4 technical report}.
\newblock \emph{Preprint}, arXiv:2607.02770.

\bibitem[{Geng et~al.(2023)Geng, Josifoski, Peyrard, and West}]{DBLP:conf/emnlp/GengJP023}
Saibo Geng, Martin Josifoski, Maxime Peyrard, and Robert West. 2023.
\newblock \href {https://doi.org/10.18653/V1/2023.EMNLP-MAIN.674} {Grammar-constrained decoding for structured {NLP} tasks without finetuning}.
\newblock In \emph{Proceedings of the 2023 Conference on Empirical Methods in Natural Language Processing, {EMNLP} 2023, Singapore, December 6-10, 2023}, pages 10932--10952. Association for Computational Linguistics.

\bibitem[{{Google}(2026)}]{google2026antigravity}
{Google}. 2026.
\newblock \href {https://antigravity.google/} {{Google Antigravity}}.
\newblock Computer software. Accessed: November 26, 2026.

\bibitem[{Haas and Tadepalli(2026)}]{haas2026deepresearch}
Lukas Haas and Srinivas Tadepalli. 2026.
\newblock \href {https://blog.google/innovation-and-ai/models-and-research/gemini-models/next-generation-gemini-deep-research/} {Deep research max: A step change for autonomous research agents}.
\newblock Accessed: December 1, 2026.

\bibitem[{Jarrett(2026)}]{jarrett2026schoolmeals}
Haylee Jarrett. 2026.
\newblock \href {https://greenspace.seattle.gov/2026/04/city-announces-universal-school-meals-all-year-preschool-program-and-more-investments-to-make-seattle-affordable-for-families-with-families-education-preschool-and-p/} {City announces universal school meals, all-year preschool program, and more investments to make seattle affordable for families with families, education, preschool, and promise (fepp) levy}.
\newblock Accessed: November 23, 2026.

\bibitem[{Joshi et~al.(2026)Joshi, Shethia, Dao, and Lam}]{joshi2026sliders}
Harshit Joshi, Priyank Shethia, Jadelynn Dao, and Monica Lam. 2026.
\newblock \href {https://openreview.net/forum?id=LbmCSLInX7} {{SLIDERS}: Evidence synthesis with autonomous database reconciliation for systematic reviews}.
\newblock In \emph{The Fortieth Annual Conference on Neural Information Processing Systems}.

\bibitem[{Kim et~al.(2025)Kim, Vaughan, Liao, Lombrozo, and Russakovsky}]{10.1145/3706598.3714020}
Sunnie S.~Y. Kim, Jennifer~Wortman Vaughan, Q.~Vera Liao, Tania Lombrozo, and Olga Russakovsky. 2025.
\newblock \href {https://doi.org/10.1145/3706598.3714020} {Fostering appropriate reliance on large language models: The role of explanations, sources, and inconsistencies}.
\newblock In \emph{Proceedings of the 2025 CHI Conference on Human Factors in Computing Systems}, CHI '25, New York, NY, USA. Association for Computing Machinery.

\bibitem[{Kosuri et~al.(2026)Kosuri, Bhosale, Glick, Carrasco-Labra, and Callison-Burch}]{kosuri-etal-2026-evistreams}
Sai~Karthik Kosuri, Ankita~Shashikant Bhosale, Michael Glick, Alonso Carrasco-Labra, and Chris Callison-Burch. 2026.
\newblock \href {https://doi.org/10.18653/2026.emnlp-demos.72} {{E}vi{S}treams: Human-in-the-loop {AI} data extraction for systematic reviews in medicine}.
\newblock In \emph{Proceedings of the 2026 Conference on Empirical Methods in Natural Language Processing: System Demonstrations}, pages 759--770, Budapest, Hungary. Association for Computational Linguistics.

\bibitem[{Levy et~al.(2026)Levy, Habba, Mintz, Raveh, Keydar, and Stanovsky}]{DBLP:conf/acl/LevyHMRKS26}
Shahar Levy, Eliya Habba, Reshef Mintz, Barak Raveh, Renana Keydar, and Gabriel Stanovsky. 2026.
\newblock \href {https://doi.org/10.18653/V1/2026.ACL-DEMO.22} {Schematiq: From research question to structured data through interactive schema discovery}.
\newblock In \emph{Proceedings of the 64th Annual Meeting of the Association for Computational Linguistics (Volume 3: System Demonstrations), {ACL} 2026, San Diego, California, United States, July 2-7, 2026}, pages 220--230. Association for Computational Linguistics.

\bibitem[{Li et~al.(2026{\natexlab{a}})Li, Jiang, Ma, Zhang, Nie, Zhang, Zou, Xie, Zhang, and Chen}]{DBLP:conf/emnlp/LiJMZNZZXZC26}
Zhuofeng Li, Dongfu Jiang, Xueguang Ma, Haoxiang Zhang, Ping Nie, Yuyu Zhang, Kai Zou, Jianwen Xie, Yu~Zhang, and Wenhu Chen. 2026{\natexlab{a}}.
\newblock \href {https://aclanthology.org/2026.emnlp-main.42/} {Openresearcher: {A} fully open pipeline for long-horizon deep research trajectory synthesis}.
\newblock In \emph{Proceedings of the 2026 Conference on Empirical Methods in Natural Language Processing, {EMNLP} 2026, Budapest, Hungary, October 24-29, 2026}, pages 908--937. Association for Computational Linguistics.

\bibitem[{Li et~al.(2026{\natexlab{b}})Li, Guan, Zhang, Huang, Zhou, Lai, Yan, Jiang, Xie, Huang, Zhang, and Zhou}]{li2026webweaver}
Zijian Li, Xin Guan, Bo~Zhang, Shen Huang, Houquan Zhou, Shaopeng Lai, Ming Yan, Yong Jiang, Pengjun Xie, Fei Huang, Jun Zhang, and Jingren Zhou. 2026{\natexlab{b}}.
\newblock \href {https://openreview.net/forum?id=MtNCJjlrKt} {Webweaver: Structuring web-scale evidence with dynamic outlines for open-ended deep research}.
\newblock In \emph{The Fourteenth International Conference on Learning Representations}.

\bibitem[{Li et~al.(2025)Li, Shareghi, and Collier}]{DBLP:conf/acl/LiSC25a}
Zongqian Li, Ehsan Shareghi, and Nigel Collier. 2025.
\newblock \href {https://doi.org/10.18653/V1/2025.ACL-DEMO.14} {Reasongraph: Visualization of reasoning methods and extended inference paths}.
\newblock In \emph{Proceedings of the 63rd Annual Meeting of the Association for Computational Linguistics (Volume 3: System Demonstrations), {ACL} 2025, Vienna, Austria, July 27 - August 1, 2025}, pages 140--147. Association for Computational Linguistics.

\bibitem[{Liu et~al.(2025)Liu, Blanton, Elazar, Min, Chen, Chheda{-}Kothary, Tran, Bischoff, Marsh, Schmitz, Trier, Sarnat, James, Borchardt, Kuehl, Cheng, Farley, Anderson, Albright, Schoenick, Soldaini, Groeneveld, Pang, Koh, Smith, Lebrecht, Choi, Hajishirzi, Farhadi, and Dodge}]{DBLP:conf/acl/0010BEMCCTBM0TS25}
Jiacheng Liu, Taylor Blanton, Yanai Elazar, Sewon Min, Yen{-}Sung Chen, Arnavi Chheda{-}Kothary, Huy Tran, Byron Bischoff, Eric Marsh, Michael Schmitz, Cassidy Trier, Aaron Sarnat, Jenna James, Jon Borchardt, Bailey Kuehl, Evie~Yu{-}Yen Cheng, Karen Farley, Taira Anderson, David Albright, and 11 others. 2025.
\newblock \href {https://doi.org/10.18653/V1/2025.ACL-DEMO.18} {Olmotrace: Tracing language model outputs back to trillions of training tokens}.
\newblock In \emph{Proceedings of the 63rd Annual Meeting of the Association for Computational Linguistics (Volume 3: System Demonstrations), {ACL} 2025, Vienna, Austria, July 27 - August 1, 2025}, pages 178--188. Association for Computational Linguistics.

\bibitem[{Magesh et~al.(2025)Magesh, Surani, Dahl, Suzgun, Manning, and Ho}]{magesh2025hallucination}
Varun Magesh, Faiz Surani, Matthew Dahl, Mirac Suzgun, Christopher~D. Manning, and Daniel~E. Ho. 2025.
\newblock \href {https://doi.org/10.1111/jels.12413} {Hallucination-free? assessing the reliability of leading {AI} legal research tools}.
\newblock \emph{Journal of Empirical Legal Studies}, 22(2):216--242.

\bibitem[{Martin{-}Boyle et~al.(2026)Martin{-}Boyle, Leckey, Brown, and Kaur}]{DBLP:conf/chi/Martin-BoyleLBK26}
Anna Martin{-}Boyle, Cara A.~C. Leckey, Martha~C. Brown, and Harmanpreet Kaur. 2026.
\newblock \href {https://doi.org/10.1145/3772318.3791101} {Papertrail: {A} claim-evidence interface for grounding provenance in llm-based scholarly q{\&}a}.
\newblock In \emph{Proceedings of the 2026 {CHI} Conference on Human Factors in Computing Systems, {CHI} 2026, Barcelona, Spain, April 13-17, 2026}, pages 621:1--621:25. {ACM}.

\bibitem[{Nguyen et~al.(2026)Nguyen, Terol, Freedman, and Seward}]{nguyen2026epsteinfilesengineagentic}
Duy~K. Nguyen, Teresa~Mondría Terol, Dylan Freedman, and Zach Seward. 2026.
\newblock \href {https://arxiv.org/abs/2609.30611} {Epstein files engine: Agentic search for investigative journalism}.
\newblock \emph{Preprint}, arXiv:2609.30611.

\bibitem[{Nishal et~al.(2026)Nishal, Lee, Diakopoulos, and Vaughan}]{DBLP:conf/chi/NishalLDV26}
Sachita Nishal, Mina Lee, Nicholas Diakopoulos, and Jennifer~Wortman Vaughan. 2026.
\newblock \href {https://doi.org/10.1145/3772318.3790372} {"{H}elping me versus doing it for me": Designing for agency in llm-infused writing tools for science journalism}.
\newblock In \emph{Proceedings of the 2026 {CHI} Conference on Human Factors in Computing Systems, {CHI} 2026, Barcelona, Spain, April 13-17, 2026}, pages 970:1--970:20. {ACM}.

\bibitem[{{NVIDIA}(2026)}]{nvidia2026aiq}
{NVIDIA}. 2026.
\newblock \href {https://docs.nvidia.com/aiq-blueprint/2.0.0/index.html} {{NVIDIA AI-Q Blueprint}}.
\newblock Version 2.0.0. Accessed: December 1, 2026.

\bibitem[{{OpenAI}(2024)}]{openai2024structuredoutputs}
{OpenAI}. 2024.
\newblock \href {https://openai.com/index/introducing-structured-outputs-in-the-api/} {Introducing structured outputs in the api}.
\newblock Accessed: November 11, 2026.

\bibitem[{{OpenAI}(2025)}]{openai2025deepresearch}
{OpenAI}. 2025.
\newblock \href {https://openai.com/index/introducing-deep-research/} {Introducing deep research}.
\newblock Accessed: December 1, 2026.

\bibitem[{Ramu et~al.(2024)Ramu, Goswami, Saxena, and Srinivasan}]{DBLP:conf/emnlp/RamuGSS24}
Pritika Ramu, Koustava Goswami, Apoorv Saxena, and Balaji~Vasan Srinivasan. 2024.
\newblock \href {https://doi.org/10.18653/V1/2024.EMNLP-MAIN.985} {Enhancing post-hoc attributions in long document comprehension via coarse grained answer decomposition}.
\newblock In \emph{Proceedings of the 2024 Conference on Empirical Methods in Natural Language Processing, {EMNLP} 2024, Miami, FL, USA, November 12-16, 2024}, pages 17790--17806. Association for Computational Linguistics.

\bibitem[{Sancheti et~al.(2024)Sancheti, Goswami, and Srinivasan}]{DBLP:conf/starsem/SanchetiGS24}
Abhilasha Sancheti, Koustava Goswami, and Balaji~Vasan Srinivasan. 2024.
\newblock \href {https://doi.org/10.18653/V1/2024.STARSEM-1.4} {Post-hoc answer attribution for grounded and trustworthy long document comprehension: Task, insights, and challenges}.
\newblock In \emph{Proceedings of the 13th Joint Conference on Lexical and Computational Semantics, *SEM 2024, Mexico City, Mexico, June 20-21, 2024}, pages 49--57. Association for Computational Linguistics.

\bibitem[{Schreieder et~al.(2026)Schreieder, Schopf, and F{\"{a}}rber}]{DBLP:conf/acl/SchreiederSF26}
Tobias Schreieder, Tim Schopf, and Michael F{\"{a}}rber. 2026.
\newblock \href {https://doi.org/10.18653/V1/2026.ACL-LONG.1430} {Attribution, citation, and quotation: {A} survey of evidence-based text generation with large language models}.
\newblock In \emph{Proceedings of the 64th Annual Meeting of the Association for Computational Linguistics (Volume 1: Long Papers), {ACL} 2026, San Diego, California, United States, July 2-7, 2026}, pages 30956--31000. Association for Computational Linguistics.

\bibitem[{{Seattle Office of the Mayor}(2026)}]{cityofseattle2026mayorblogpost}
{Seattle Office of the Mayor}. 2026.
\newblock \href {https://wilson.seattle.gov/2026/04/29/mayor-wilson-announces-major-new-investments-to-make-seattle-a-better-and-more-affordable-place-to-raise-a-family/} {Mayor wilson announces major new investments to make seattle a better and more affordable place to raise a family}.
\newblock Accessed: November 23, 2026.

\bibitem[{Shao et~al.(2026)Shao, Asai, Shen, Ivison, Kishore, Zhuo, Zhao, Park, Finlayson, Sontag, Murray, Min, Dasigi, Soldaini, Brahman, Yih, Wu, Zettlemoyer, Kim, Hajishirzi, and Koh}]{pmlr-v306-shao26a}
Rulin Shao, Akari Asai, Shannon~Zejiang Shen, Hamish Ivison, Varsha Kishore, Jingming Zhuo, Xinran Zhao, Molly Park, Samuel~G. Finlayson, David Sontag, Tyler Murray, Sewon Min, Pradeep Dasigi, Luca Soldaini, Faeze Brahman, Wen-Tau Yih, Tongshuang Wu, Luke Zettlemoyer, Yoon Kim, and 2 others. 2026.
\newblock \href {https://proceedings.mlr.press/v306/shao26a.html} {{DR} tulu: Reinforcement learning with evolving rubrics for deep research}.
\newblock In \emph{Proceedings of the 43rd International Conference on Machine Learning}, volume 306 of \emph{Proceedings of Machine Learning Research}, pages 110046--110101. PMLR.

\bibitem[{Singh et~al.(2025)Singh, Chang, Haddad, Naik, Hwang, Kinney, Weld, Downey, and Feldman}]{DBLP:conf/acl/SinghCHNHKWDF25}
Amanpreet Singh, Joseph~Chee Chang, Dany Haddad, Aakanksha Naik, Jena~D. Hwang, Rodney Kinney, Daniel~S. Weld, Doug Downey, and Sergey Feldman. 2025.
\newblock \href {https://doi.org/10.18653/V1/2025.ACL-DEMO.49} {Ai2 scholar {QA:} organized literature synthesis with attribution}.
\newblock In \emph{Proceedings of the 63rd Annual Meeting of the Association for Computational Linguistics (Volume 3: System Demonstrations), {ACL} 2025, Vienna, Austria, July 27 - August 1, 2025}, pages 513--523. Association for Computational Linguistics.

\bibitem[{Slobodkin et~al.(2024)Slobodkin, Hirsch, Cattan, Schuster, and Dagan}]{DBLP:conf/acl/SlobodkinHCSD24}
Aviv Slobodkin, Eran Hirsch, Arie Cattan, Tal Schuster, and Ido Dagan. 2024.
\newblock \href {https://doi.org/10.18653/V1/2024.ACL-LONG.182} {Attribute first, then generate: Locally-attributable grounded text generation}.
\newblock In \emph{Proceedings of the 62nd Annual Meeting of the Association for Computational Linguistics (Volume 1: Long Papers), {ACL} 2024, Bangkok, Thailand, August 11-16, 2024}, pages 3309--3344. Association for Computational Linguistics.

\bibitem[{Tang and Yang(2024)}]{tang2024multihoprag}
Yixuan Tang and Yi~Yang. 2024.
\newblock \href {https://openreview.net/forum?id=t4eB3zYWBK} {Multihop-{RAG}: Benchmarking retrieval-augmented generation for multi-hop queries}.
\newblock In \emph{First Conference on Language Modeling}.

\bibitem[{Theologitis et~al.(2026)Theologitis, Light, Li, Newman, Tsvetkov, and Suciu}]{DBLP:journals/corr/abs-2609-27173}
Michael Theologitis, Dean Light, Shuyue~Stella Li, Benjamin Newman, Yulia Tsvetkov, and Dan Suciu. 2026.
\newblock \href {https://doi.org/10.48550/ARXIV.2609.27173} {Realize what matters: Principled context representation for large-scale reasoning}.
\newblock \emph{CoRR}, abs/2609.27173.

\bibitem[{Wan et~al.(2025)Wan, Hirsch, Stengel-Eskin, Dagan, and Bansal}]{wan2025generationprograms}
David Wan, Eran Hirsch, Elias Stengel-Eskin, Ido Dagan, and Mohit Bansal. 2025.
\newblock \href {https://openreview.net/forum?id=zTKYKiWzIm} {Generationprograms: Fine-grained attribution with executable programs}.
\newblock In \emph{Second Conference on Language Modeling}.

\bibitem[{Wang et~al.(2025)Wang, Li, Song, Xu, Tang, Zhuge, Pan, Song, Li, Singh, Tran, Li, Ma, Zheng, Qian, Shao, Muennighoff, Zhang, Hui, Lin, Brennan, Peng, Ji, and Neubig}]{wang2025openhands}
Xingyao Wang, Boxuan Li, Yufan Song, Frank~F. Xu, Xiangru Tang, Mingchen Zhuge, Jiayi Pan, Yueqi Song, Bowen Li, Jaskirat Singh, Hoang~H. Tran, Fuqiang Li, Ren Ma, Mingzhang Zheng, Bill Qian, Yanjun Shao, Niklas Muennighoff, Yizhe Zhang, Binyuan Hui, and 5 others. 2025.
\newblock \href {https://openreview.net/forum?id=OJd3ayDDoF} {Openhands: An open platform for {AI} software developers as generalist agents}.
\newblock In \emph{The Thirteenth International Conference on Learning Representations}.

\bibitem[{Warren et~al.(2025)Warren, Shklovski, and Augenstein}]{DBLP:conf/chi/WarrenSA25}
Greta Warren, Irina Shklovski, and Isabelle Augenstein. 2025.
\newblock \href {https://doi.org/10.1145/3706598.3713277} {Show me the work: Fact-checkers' requirements for explainable automated fact-checking}.
\newblock In \emph{Proceedings of the 2025 {CHI} Conference on Human Factors in Computing Systems, {CHI} 2025, YokohamaJapan, 26 April 2025- 1 May 2025}, pages 421:1--421:21. {ACM}.

\bibitem[{Wolfe and Mitra(2024)}]{DBLP:conf/fat/WolfeM24}
Robert Wolfe and Tanushree Mitra. 2024.
\newblock \href {https://doi.org/10.1145/3630106.3658987} {The impact and opportunities of generative {AI} in fact-checking}.
\newblock In \emph{The 2024 {ACM} Conference on Fairness, Accountability, and Transparency, FAccT 2024, Rio de Janeiro, Brazil, June 3-6, 2024}, pages 1531--1543. {ACM}.

\bibitem[{Xi et~al.(2026)Xi, Lin, Xiao, Zhou, Shan, Gao, Zhu, Liu, Yu, and Zhang}]{DBLP:conf/acl/XiLXZSGZLYZ26}
Yunjia Xi, Jianghao Lin, Yongzhao Xiao, Zheli Zhou, Rong Shan, Te~Gao, Jiachen Zhu, Weiwen Liu, Yong Yu, and Weinan Zhang. 2026.
\newblock \href {https://doi.org/10.18653/V1/2026.ACL-LONG.374} {A survey of large language model-based search agents}.
\newblock In \emph{Proceedings of the 64th Annual Meeting of the Association for Computational Linguistics (Volume 1: Long Papers), {ACL} 2026, San Diego, California, United States, July 2-7, 2026}, pages 8244--8279. Association for Computational Linguistics.

\bibitem[{Zhang et~al.(2025{\natexlab{a}})Zhang, Bai, Lv, Gu, Liu, Zou, Cao, Hou, Dong, Feng, and Li}]{DBLP:conf/acl/ZhangBLGLZC0DFL25}
Jiajie Zhang, Yushi Bai, Xin Lv, Wanjun Gu, Danqing Liu, Minhao Zou, Shulin Cao, Lei Hou, Yuxiao Dong, Ling Feng, and Juanzi Li. 2025{\natexlab{a}}.
\newblock \href {https://doi.org/10.18653/V1/2025.FINDINGS-ACL.264} {Longcite: Enabling llms to generate fine-grained citations in long-context {QA}}.
\newblock In \emph{Findings of the Association for Computational Linguistics, {ACL} 2025, Vienna, Austria, July 27 - August 1, 2025}, volume {ACL} 2025 of \emph{Findings of {ACL}}, pages 5098--5122. Association for Computational Linguistics.

\bibitem[{Zhang et~al.(2026{\natexlab{a}})Zhang, Chen, Commodore{-}Mensah, and Oberst}]{DBLP:journals/corr/abs-2609-15964}
Jiashuo Zhang, Yuling Chen, Yvonne Commodore{-}Mensah, and Michael Oberst. 2026{\natexlab{a}}.
\newblock \href {https://doi.org/10.48550/ARXIV.2609.15964} {Verifiable by construction: Claim-level evaluation of verbatim citation in clinical question answering}.
\newblock \emph{CoRR}, abs/2609.15964.

\bibitem[{Zhang et~al.(2026{\natexlab{b}})Zhang, Zheng, Cao, Lu, Lin, Zheng, Han, and Sun}]{zhang-etal-2026-reasoninglens}
Jun Zhang, Jiasheng Zheng, Boxi Cao, Yaojie Lu, Hongyu Lin, Jia Zheng, Xianpei Han, and Le~Sun. 2026{\natexlab{b}}.
\newblock \href {https://doi.org/10.18653/2026.emnlp-demos.4} {{R}easoning{L}ens: Hierarchical visualization and diagnostic auditing for large reasoning models}.
\newblock In \emph{Proceedings of the 2026 Conference on Empirical Methods in Natural Language Processing: System Demonstrations}, pages 36--45, Budapest, Hungary. Association for Computational Linguistics.

\bibitem[{Zhang et~al.(2025{\natexlab{b}})Zhang, Yin, Zhang, Liu, Han, Zhang, Li, Wang, Wang, Chen, and Wu}]{DBLP:conf/icml/ZhangY0LHZL0W0W25}
Shaokun Zhang, Ming Yin, Jieyu Zhang, Jiale Liu, Zhiguang Han, Jingyang Zhang, Beibin Li, Chi Wang, Huazheng Wang, Yiran Chen, and Qingyun Wu. 2025{\natexlab{b}}.
\newblock \href {https://proceedings.mlr.press/v267/zhang25cq.html} {Which agent causes task failures and when? on automated failure attribution of {LLM} multi-agent systems}.
\newblock In \emph{Forty-second International Conference on Machine Learning, {ICML} 2025, Vancouver, BC, Canada, July 13-19, 2025}, volume 267 of \emph{Proceedings of Machine Learning Research}. {PMLR} / OpenReview.net.

\end{thebibliography}

\FloatBarrier

\clearpage

\appendix

\begin{figure*}[t]
  \centering
  \begin{subfigure}[t]{0.32\textwidth}
    \centering
    \includegraphics[width=\linewidth]{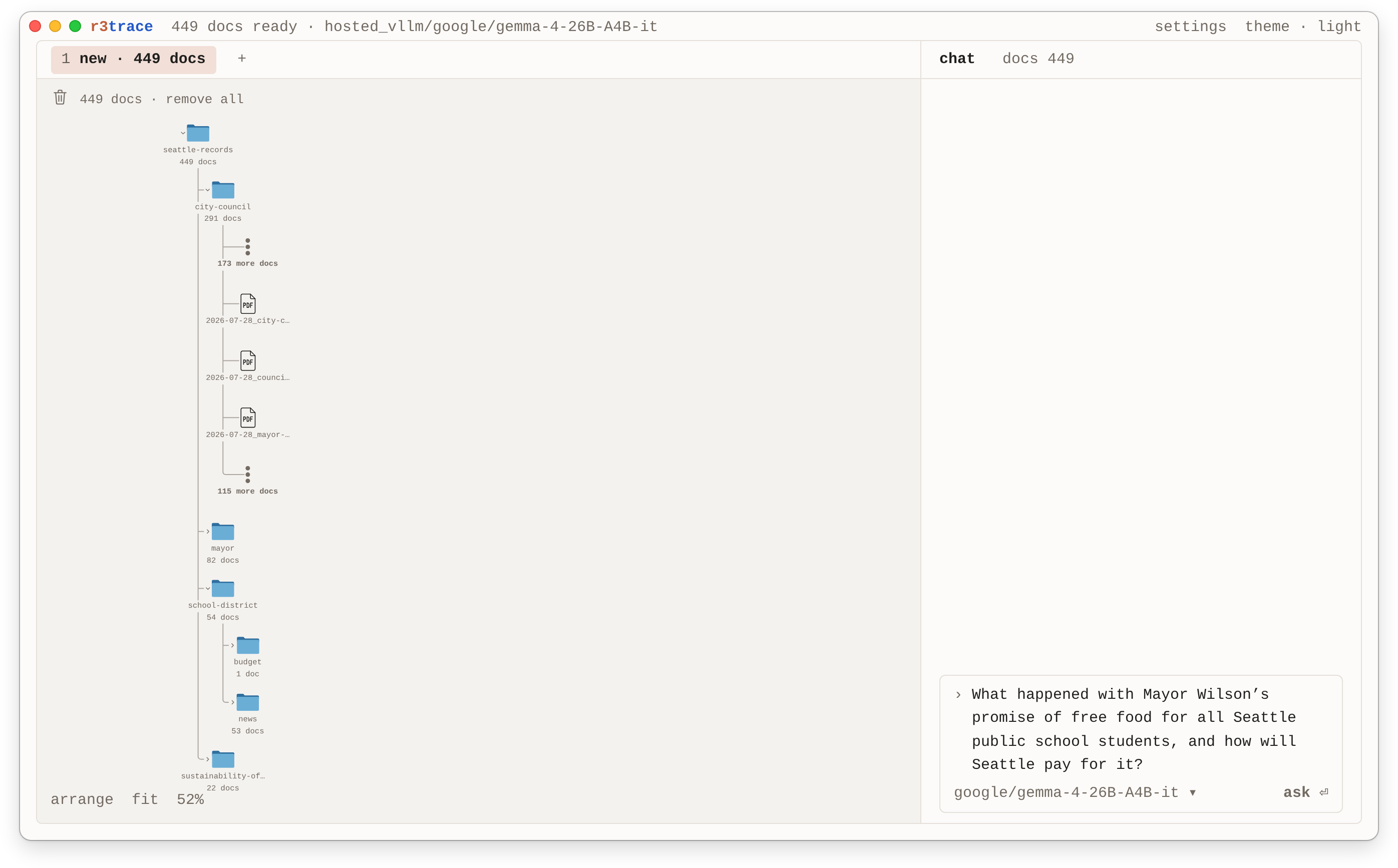}
    \caption{The journalist imports the documents, and types the question.}
    \label{fig:ui-walkthrough-start}
  \end{subfigure}\hfill
  \begin{subfigure}[t]{0.32\textwidth}
    \centering
    \includegraphics[width=\linewidth]{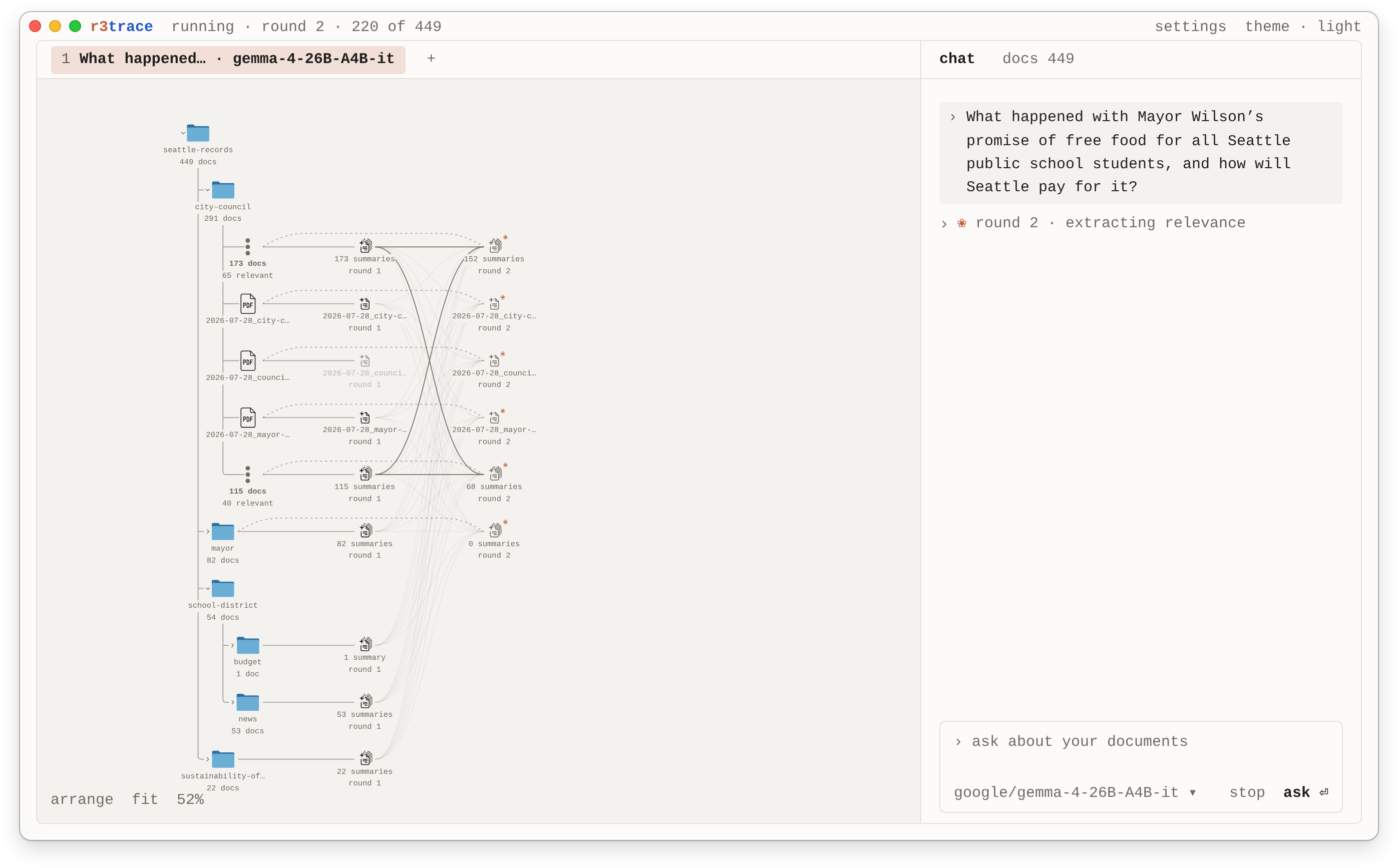}
    \caption{Second summarization round is in progress.}
    \label{fig:ui-walkthrough-rounds}
  \end{subfigure}\hfill
  \begin{subfigure}[t]{0.32\textwidth}
    \centering
    \includegraphics[width=\linewidth]{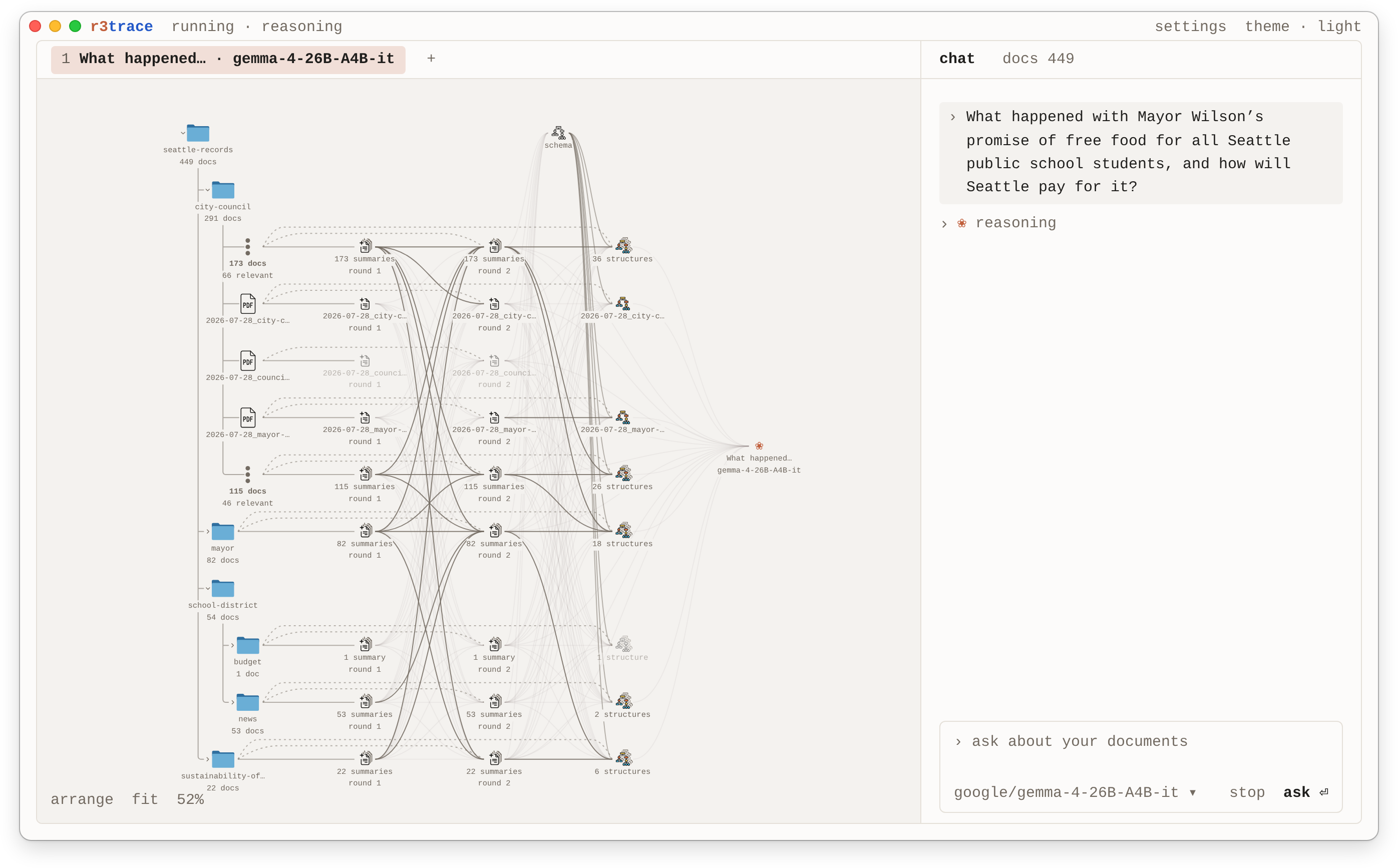}
    \caption{Structured artifacts are built and the LM is reasoning/answering.}
    \label{fig:ui-walkthrough-structures}
  \end{subfigure}

  \vspace{2mm}

  \begin{subfigure}[t]{0.32\textwidth}
    \centering
    \includegraphics[width=\linewidth]{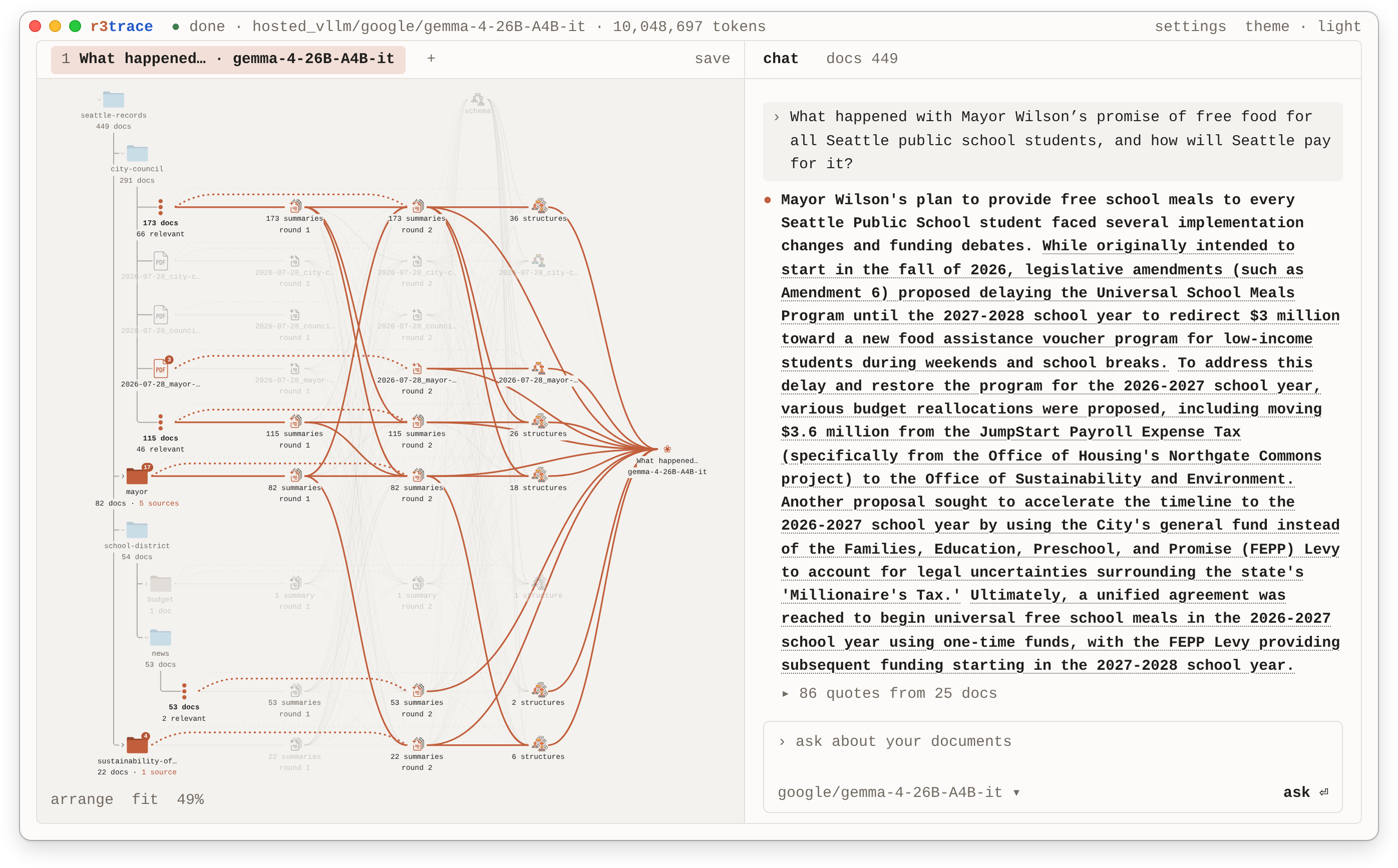}
    \caption{Answer and its full, \textcolor{r3orange}{coarse-grained evidence trail} (see \S\ref{sec:answering}).}
    \label{fig:ui-walkthrough-answer}
  \end{subfigure}\hfill
  \begin{subfigure}[t]{0.32\textwidth}
    \centering
    \includegraphics[width=\linewidth]{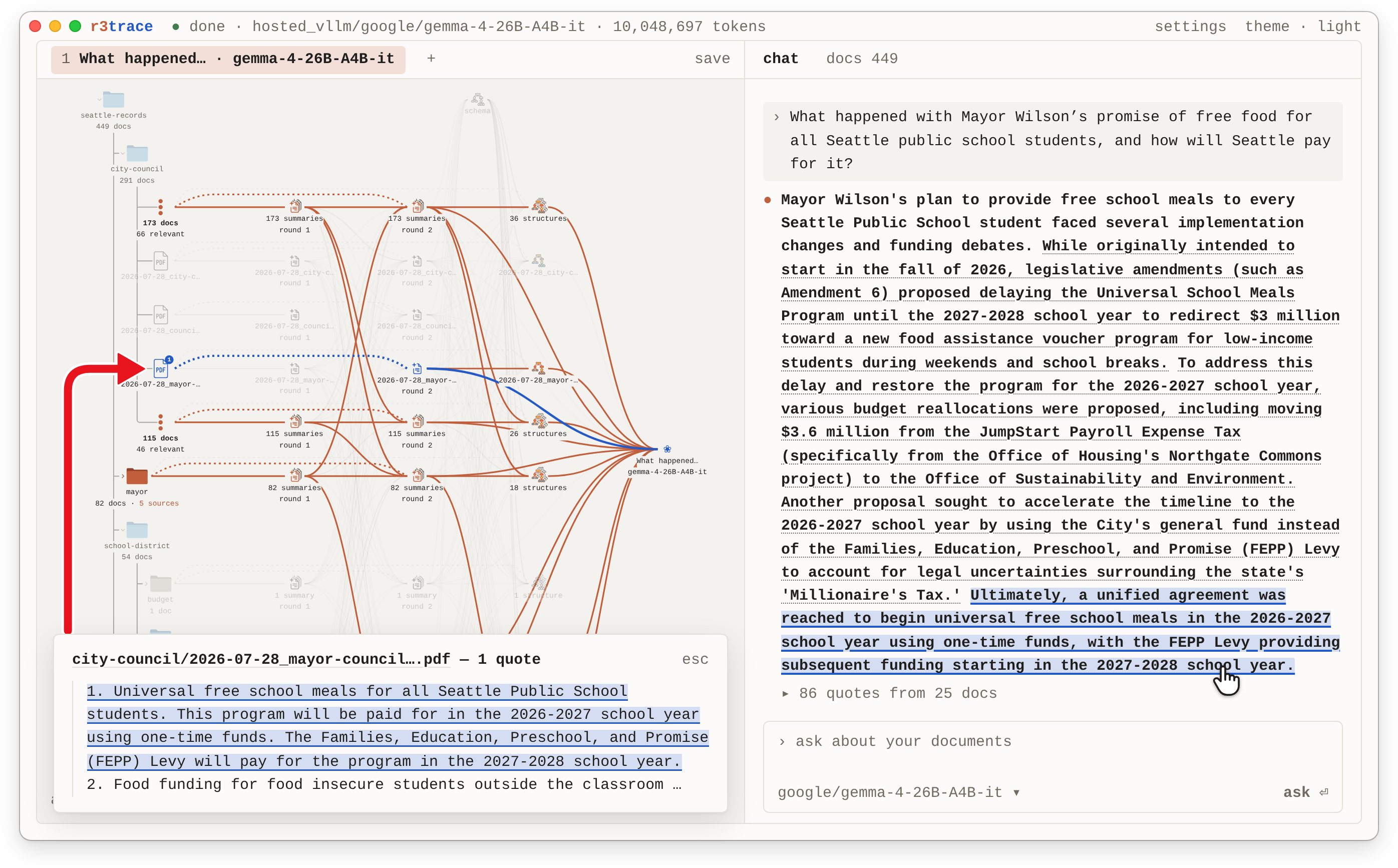}
    \caption{Hovering over an answer span reveals its supporting quotes (\textcolor{r3blue}{blue trail}; \S\ref{sec:answering}).}
    \label{fig:ui-walkthrough-quote}
  \end{subfigure}\hfill
  \begin{subfigure}[t]{0.32\textwidth}
    \centering
    \includegraphics[width=\linewidth]{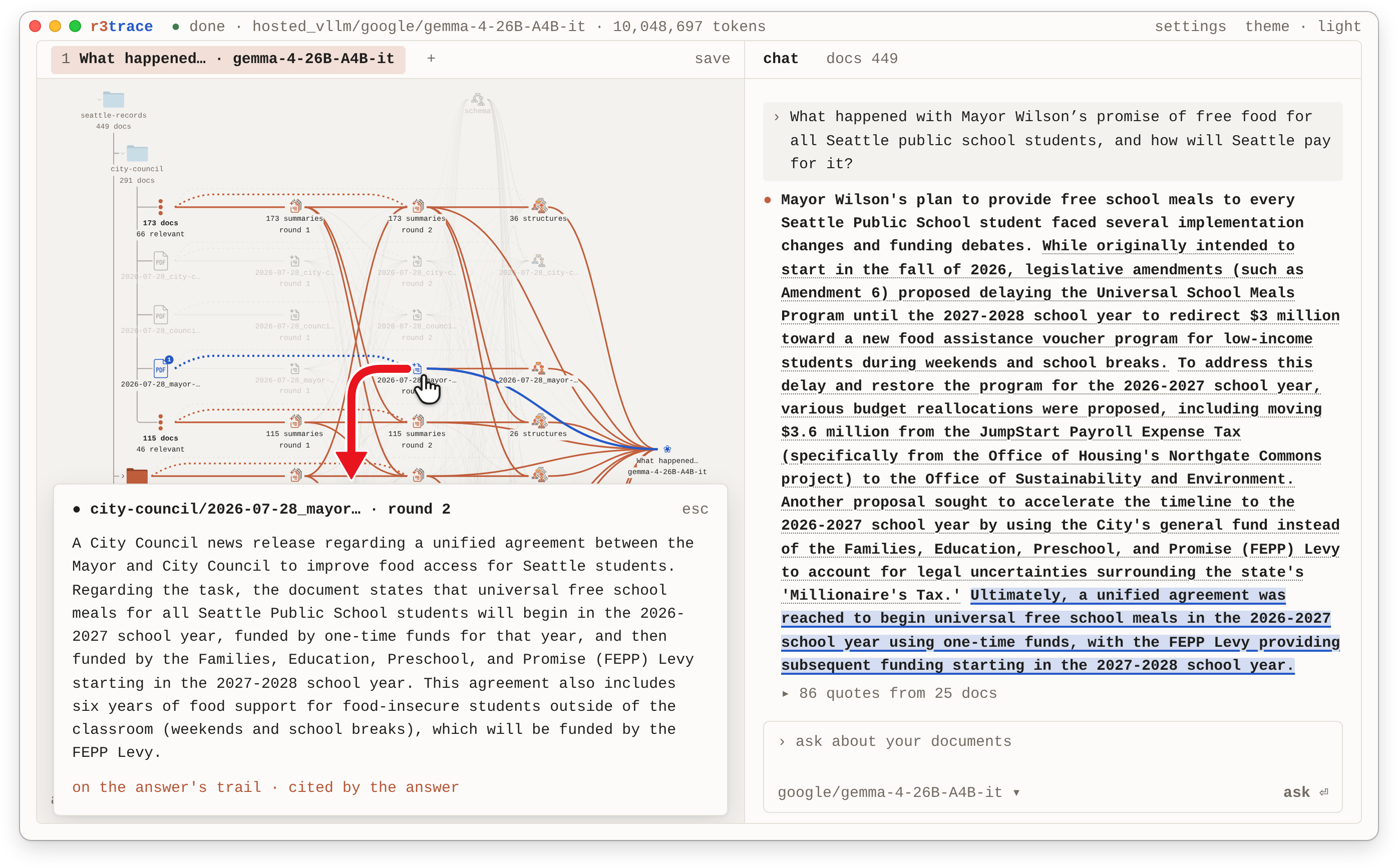}
    \caption{Clicking on any intermediate artifact in the canvas reveals its contents.}
    \label{fig:ui-walkthrough-summary}
  \end{subfigure}

  \vspace{2mm}

  \begin{subfigure}[t]{0.32\textwidth}
    \centering
    \includegraphics[width=\linewidth]{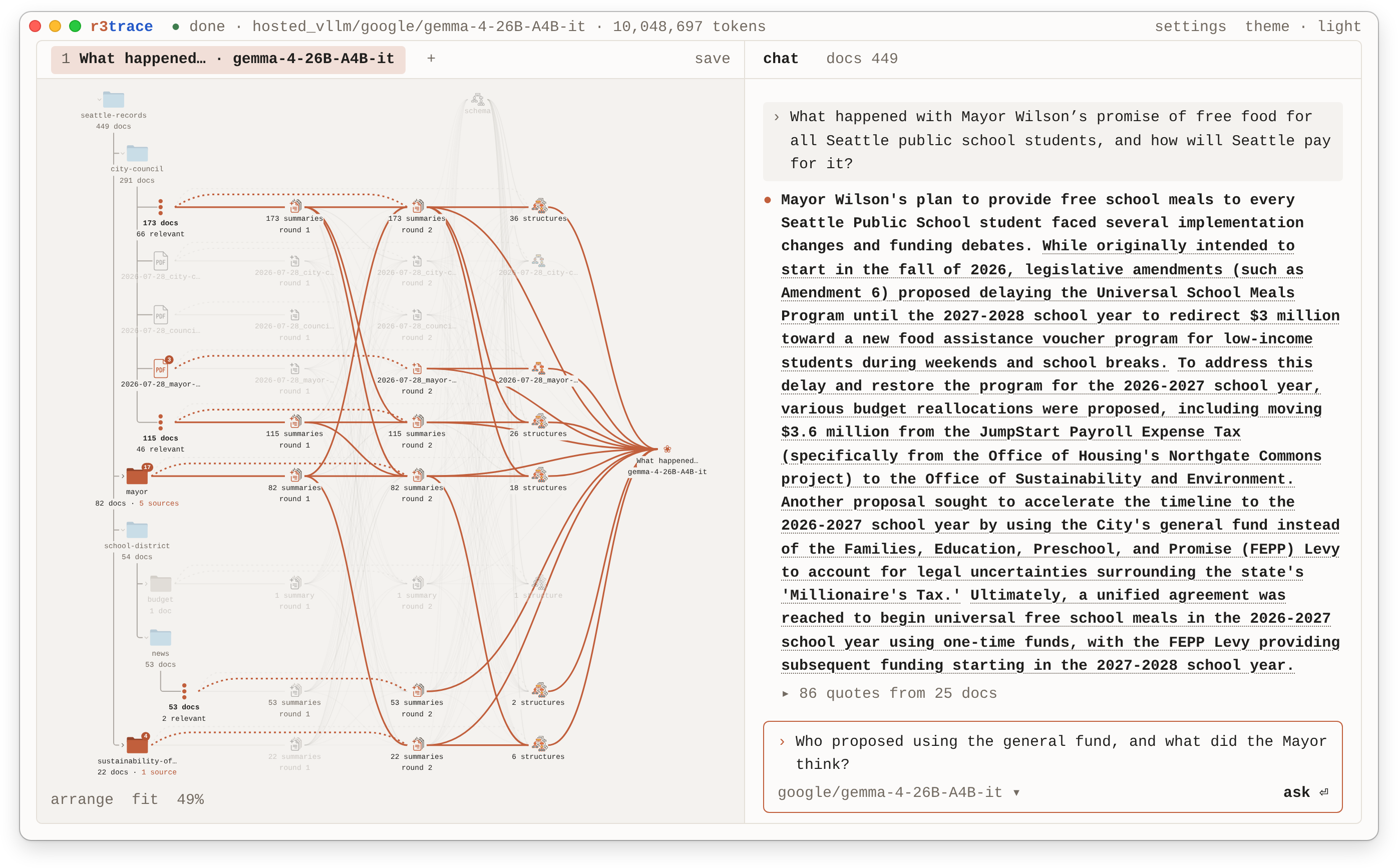}
    \caption{The journalist types a follow-up question after the first answer.}
  \end{subfigure}\hfill
  \begin{subfigure}[t]{0.32\textwidth}
    \centering
    \includegraphics[width=\linewidth]{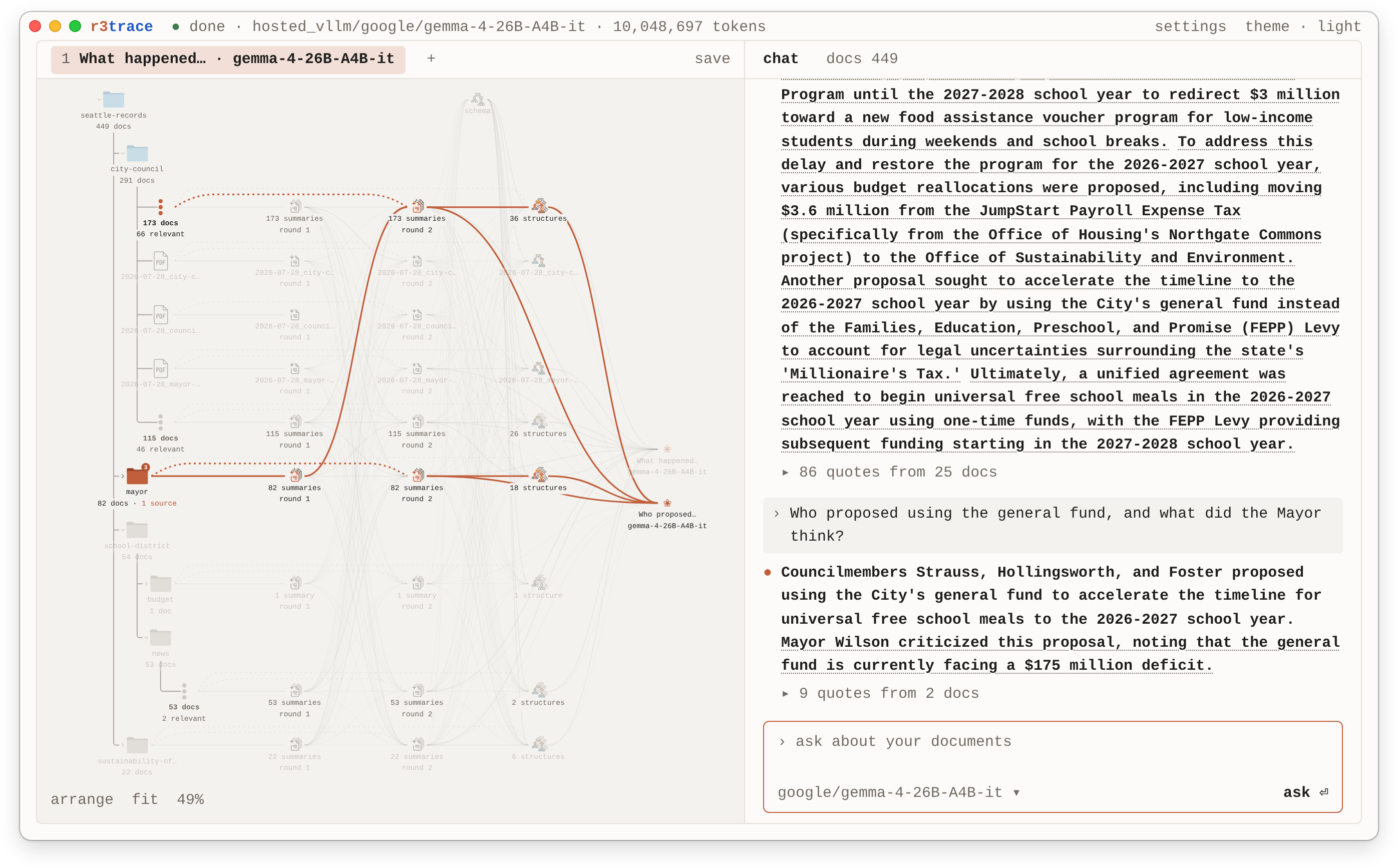}
    \caption{Follow-up answer and its own \textcolor{r3orange}{coarse-grained evidence trail} in the same canvas.}
  \end{subfigure}\hfill
  \begin{subfigure}[t]{0.32\textwidth}
    \centering
    \includegraphics[width=\linewidth]{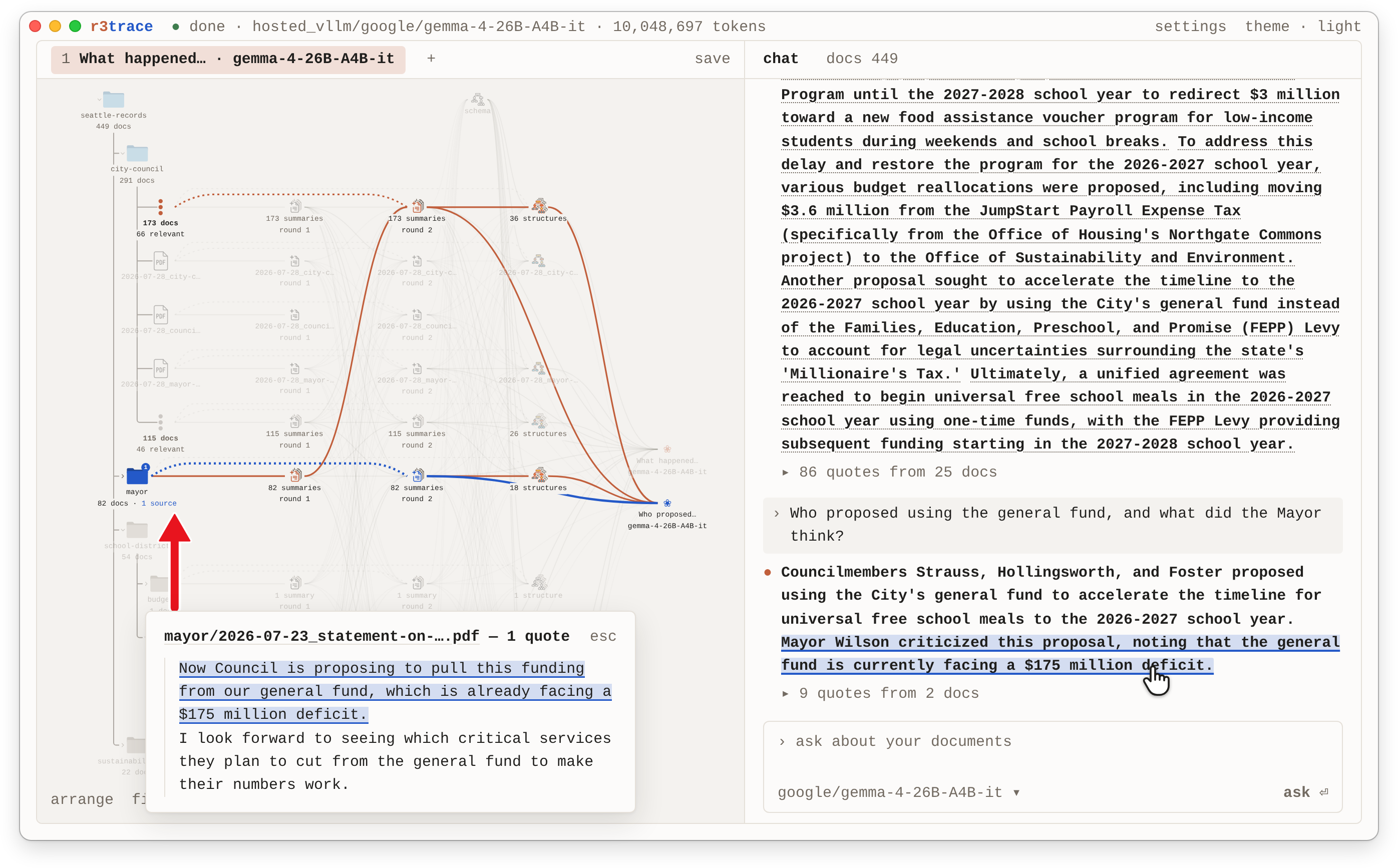}
    \caption{Its second sentence traces to one quote in the Mayor's statement (\textcolor{r3blue}{blue trail}).}
  \end{subfigure}
  \caption{Walkthrough of the Seattle school meals investigation in the \method workspace (see Figure~\ref{fig:UI}). Panels (a)--(c) show the run in progress, (d) shows the generated answer, and (e)--(f) show the journalist inspecting the evidence behind its final sentence. Panels (g)--(i) show a follow-up question with its answer generated using the \textit{existing artifacts}. Notably, the red arrows are annotations in all figures, and are not part of the interface.}
  \label{fig:ui-walkthrough}
\end{figure*}

\section{Additional System Information}\label{appendix:additional-sys-info}

\vspace{-1mm}
\noindent\textbf{File Formats.} \method supports plain text (\texttt{.txt}, \texttt{.md}, \texttt{.markdown}, \texttt{.rst}), structured text (\texttt{.json}, \texttt{.jsonl}, \texttt{.csv}, \texttt{.tsv}, \texttt{.yaml}, \texttt{.yml}, \texttt{.xml}), PDF (\texttt{.pdf}), Word (\texttt{.docx}), HTML (\texttt{.html}, \texttt{.htm}), and ZIP archives (\texttt{.zip}). We process these using \texttt{pypdf} for PDFs, \texttt{mammoth} and \texttt{markdownify} for Word, \texttt{BeautifulSoup} and \texttt{markdownify} for HTML, and \texttt{zipfile} for archives.

\vspace{1mm}
\noindent \textbf{Settings.} Users can configure the number of rounds (\S\ref{sec:original-r3con-pipeline}), and select any LM supported by \texttt{LiteLLM}.

\vspace{1mm}
\noindent \textbf{Fault Tolerance} \method saves intermediate results throughout a run. If a run is interrupted (e.g., due to an API outage), users can resume it without repeating the work already done. Failed API calls are retried with exponential backoff, and documents that repeatedly fail to be processed are skipped and reported to the user. Users can also save completed runs and reopen them later to explore their results and ask follow-up questions.

\vspace{1.5mm}
\noindent \textbf{Follow-up Questions} Users can ask follow-up questions after a run. An LM first determines whether the existing intermediate artifacts contain the information needed to answer the new question. If so, \method reuses these artifacts to generate an answer and attribute its evidence, avoiding another pass over the document collection. Otherwise, \method starts a new run over the same documents. Users can also choose a different LM for their follow-up questions.

\vspace{-1mm}
\section{Additional Interface Details}\label{appendix:user-interface}

\vspace{-1mm}
\noindent \textbf{Reducing Visual Clutter.} To reduce visual clutter, the canvas automatically greys out artifacts that are not used by the answer and collapses irrelevant folders, as shown in Figure~\ref{fig:ui-walkthrough-answer}. It also displays the number of supporting quotes beneath each collapsed folder or individual file, helping users assess the evidence at a glance.

\vspace{1mm}
\noindent \textbf{End-to-end Example Use Case.} In Figure~\ref{fig:ui-walkthrough}, we walk through the journalist's investigation, from importing the documents and asking a question to inspecting the generated answer, its supporting evidence, and the intermediate artifacts.

\section{System Analyses}\label{appendix:additional-analysis}

\noindent\textbf{Reliability of quote matching.} As shown in Table~\ref{tab:appendix-quote-matching-results}, across the Gemma 4 family of models, our four-step matching procedure (\S\ref{sec:tracking-evidence}) reduces the proportion of unmatched quotes from roughly $10\%$ with exact matching alone to under $1\%$.

\begin{table}[htbp]
    \centering
    \setlength{\tabcolsep}{4pt}
    \resizebox{0.96\columnwidth}{!}{%
    \begin{tabular}{lrcccc}
        \toprule
        \textbf{Model} & \textbf{\#Quotes} & \textbf{Exact} & \makecell{\textbf{Normalized}\\\textbf{/ Ellipsis}} & \textbf{Fuzzy} & \textbf{Not Found} \\
        \csname @@input\endcsname templated/quote_matching_results.tex
        \bottomrule
    \end{tabular}}
    \vspace{-1mm}
    \caption{Quote matching results on MultiHop-RAG (\S\ref{sec:tracking-evidence}). We report the total number of quotes extracted across all rounds for the 200 questions and the percentage matched at each of the four steps.}
    \label{tab:appendix-quote-matching-results}
\end{table}

\begin{figure}[t]
  \centering
  \includegraphics[width=0.9\columnwidth]{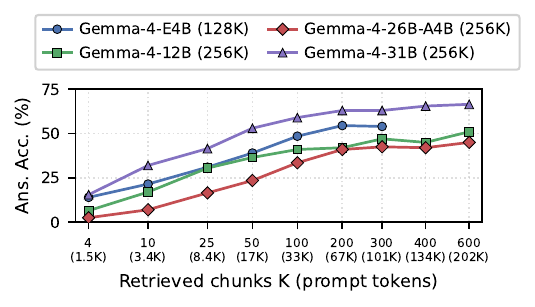}
  \vspace{-3mm}
  \caption{Answer accuracy of RAG on MultiHop-RAG as a function of the number of retrieved chunks ($K$).}
  \label{fig:rag-at-k}
\end{figure}

\begin{table}[htbp]
    \centering
    \setlength{\tabcolsep}{2pt}
    \resizebox{0.93\columnwidth}{!}{%
    \begin{tabular}{lccc}
            \toprule
        \textbf{Method} & \textbf{Precision} & \textbf{Recall} & \textbf{F1} \\
        \csname @@input\endcsname templated/evidence_attribution_results.tex
        \bottomrule
    \end{tabular}}
    \vspace{-1mm}
    \caption{Citation quality of \method on MultiHop-RAG for fine-grained (\textcolor{r3blue}{blue trail}; also the default for evaluation) and coarse-grained (\textcolor{r3orange}{orange trail}) attribution (\S\ref{sec:answering}, Figure~\ref{fig:UI}). Table~\ref{tab:evaluation-results} reports fine-grained results.}
    \label{tab:appendix-evidence-attribution-results}
\end{table}

\vspace{-4mm}
\section{Qualitative Analysis Details}\label{app:6-qualitative-analysis}

\begin{figure}[t]
    \centering
  \includegraphics[width=0.9\columnwidth]{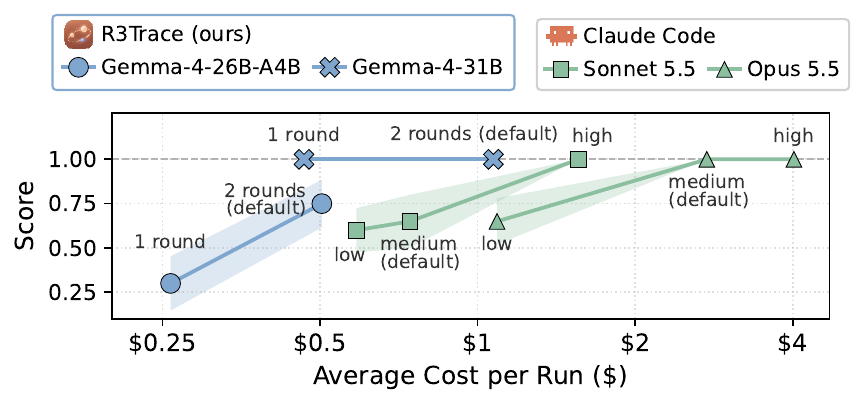}
  \vspace{-3mm}
  \caption{Answer scores and costs per run for \method and Claude Code on our running example (Figure~\ref{fig:journalist-running-example}), over 10 runs per configuration (shaded regions are SEs).}
  \label{fig:running-example-results}
\end{figure}

\vspace{-1mm}
\noindent\textbf{Setup.} We run Claude Code (v2.1.332) in headless mode with access to the 449 original files, varying the reasoning effort (low, medium, and high). We run Claude Code in its built-in sandbox without network access, restricted to the document folder, and disable its web tools and MCP servers. For \method, we vary the number of summarization rounds (one or two; two is the default). We also report average costs per run based on token usage, using the lowest available list prices on OpenRouter.

\vspace{1mm}
\noindent\textbf{Scoring.} We run each configuration ten times and use \texttt{gpt-6-luna} (default settings) to grade each answer on the two parts of the journalist's question: whether universal school meals begin in the 2026--27 school year and how they will be funded. We assign 0.5 points for each part answered correctly and report mean scores with SEs. To validate the judge, two authors independently graded 30 answers, with three random answers from each of the 10 configurations. Across 60 binary verdicts, \texttt{gpt-6-luna} agreed with the two authors in 91.7\% and 95.0\% of cases, respectively (Cohen's $\kappa = 0.75$ and $0.83$). The two authors agreed with each other in 90.0\% of cases ($\kappa = 0.67$). These results give us confidence in the reliability of the LLM judge.

\vspace{1mm}
\noindent\textbf{Effect of test-time compute.} As shown in Figure~\ref{fig:running-example-results}, Claude Code struggles with this task at lower reasoning effort levels. At low effort, \texttt{Sonnet-5.5} and \texttt{Opus-5.5} achieve scores of \score{0.60}{0.12} and \score{0.65}{0.13}, respectively. In \method, the number of summarization rounds provides a way to control the amount of test-time compute. For \texttt{Gemma-4-26B-A4B}, increasing the number of summarization rounds from one to two substantially improves the score (from \score{0.30}{0.15} to \score{0.75}{0.13}).

\end{document}